\documentclass{article}

\usepackage{PRIMEarxiv}

\usepackage[utf8]{inputenc} 
\usepackage[T1]{fontenc}    
\usepackage{hyperref}       
\usepackage{url}            
\usepackage{booktabs}       
\usepackage{amsfonts}       
\usepackage{nicefrac}       
\usepackage{microtype}      
\usepackage{lipsum}
\usepackage{fancyhdr}       
\usepackage{graphicx, comment} 
\graphicspath{{media/}}     
\usepackage{macros}

\title{High-dimensional Bayesian Inversion with Black-box Simulators
}

\author{%
  Dhruv V. Patel\\
  Stanford University\\
  Stanford, CA 94305, USA \\
  \texttt{dvpatel@stanford.edu} \\
  \And
  Jonghyun Lee \\
  University of Hawaii at Manoa\\
  Honolulu, HI 96822, USA \\
  \texttt{jonghyun.harry.lee@hawaii.edu} \\
  \AND
  Matthew W. Farthing \\
  U.S. Army ERDC \\
   Vicksburg, MS 39183, US \\
  \texttt{matthew.w.farthing@erdc.dren.mil} \\
  \And
  Peter K. Kitanidis \\
  Stanford University\\
  Stanford, CA 94305, USA \\
  \texttt{peterk@stanford.edu} \\
  \And
  Eric F. Darve \\
  Stanford University\\
  Stanford, CA 94305, USA \\
  \texttt{darve@stanford.edu} \\
}

\begin{document}

\maketitle

\begin{abstract}
Efficient black-box simulation models are fundamental in hydrology and subsurface characterization due to their accuracy in mimicking complex subsurface processes. However, they do not provide practical ways to compute derivatives, making them incompatible with current state-of-the-art derivative-based Bayesian inference techniques such as advanced MCMC methods, like Hamiltonian Monte Carlo, or methods that parameterize the posterior (Variational Inference). We address this critical issue by introducing a modular approach that combines black-box variational inference (BBVI) with deep generative priors, enabling efficient and accurate high-dimensional Bayesian inversion with a black-box forward map. Our methodology introduces a novel gradient correction term and sampling strategy tailored for BBVI, which collectively diminish gradient errors by several orders of magnitude, even with minimal batch sizes. This results in significant reduction in the number of forward model evaluations required.  Furthermore, integrating our method with Generative Adversarial Network (GAN)-based priors enables the solution of high-dimensional inverse problems. We validate our algorithm's effectiveness on multiple physics-based inverse problems using both simulated and experimental data, including a problem of hydraulic tomography. In comparison to Markov Chain Monte Carlo (MCMC) methods, our approach consistently delivers superior accuracy and substantial improvements in both statistical and computational efficiency, often by an order of magnitude.
\end{abstract}


\section{Introduction}

Scientific simulators play a pivotal role in water resources research by offering powerful tools for modeling and simulating complex phenomena in surface and subsurface hydrology \cite{kauffeldt2016technical,krysanova2017intercomparison,barthel2016groundwater,mccartney2016energy}. Their importance lies in their ability to bridge theoretical insights with real-world observations from laboratory-scale experiments \cite{xiong2016review}, field sites \cite{cardiff2020aquifer}, and remote sensing \cite{Andreadis2024first}, allowing researchers to explore and test hypotheses in a controlled and reproducible environment. These simulators facilitate the investigation of complex hydrological systems across various scales, from molecular interactions \cite{LAMMPS, gowers2019mdanalysis}, Darcy-scale flow and transport \cite{horgue2015open}, multi-phase flow in regional aquifers \cite{hammond2014evaluating,jung2017tough3}, rainfall runoff in watersheds \cite{hamman2018variable}, to global climate patterns \cite{delworth2006gfdl, williams1992simple}, enabling scientists to gain deep insights into underlying flow and transport mechanisms and behaviors. Moreover, they serve as invaluable platforms for scenario testing, risk assessment, and decision-making in various fields associated with water resources management ranging from agriculture engineering and environmental science to healthcare \cite{schwarzenbach2010global} and beyond. By providing a virtual sandbox for experimentation and analysis, scientific simulators drive innovation, advance knowledge, and contribute significantly to solving pressing real-world challenges.

The ever-increasing computational power of modern hardware, coupled with the expressiveness of advanced programming languages, has facilitated the development of increasingly complex, high-fidelity simulators. These forward model simulators excel in accurately modeling multi-scale, multi-physics, and multi-phase phenomena of interest, finding applications across a spectrum of scientific domains, from computational fluid dynamics \cite{PHASTA} to surface-subsurface flow and transport \cite{maxwell2013terrain,hammond2014evaluating} and beyond \cite{Keyes_etal_13, lei2017review, cranmer2020frontier, omidvar2021review}. Their versatility equips researchers with the means to comprehensively describe and predict system behaviors across a wide array of conditions.

While these sophisticated simulators deliver high-fidelity solutions, in many cases commonly used numerical simulators are ill-suited in integrating with applications such as sensitivity analysis \cite{song2015global}, parameter calibration and uncertainty quantification \cite{linde2017uncertainty,kitanidis1995quasi} and optimization \cite{foufoula1988gradient} that require efficient gradient computation, due to their inherent ``black-box'' nature \cite{ghorbanidehno2020recent}. To make ideas more concrete, consider a representative problem in modeling groundwater flow to predict hydraulic head from hydraulic conductivity, by solving partial differential equation(s). There are many sophisticated numerical solvers developed over the years to solve this problem. The MODFLOW software~\cite{harbaugh2005modflow, langevin2017documentation} developed by the U.S. Geological Survey is one prominent example of this. This open-source software code has been developed and maintained starting from 1980s in Fortran and is considered an international standard for simulating and predicting groundwater conditions and groundwater/surface-water interactions. The MODFLOW software family, especially previous the core version MODFLOW-2005 \cite{harbaugh2005modflow}, is still routinely being used by hydrogeologists to simulate the flow of groundwater through aquifers. Unfortunately, the production version of it does not support easy integration of modern automatic differentiation or adjoint libraries for fast gradient computation and a few development versions \cite[e.g.,][]{clemo2007modflow} were not maintained nor released in public.

Here, we refer to such a simulation model as a ``black-box simulator.'' These simulators (denoted as $\forward$) take various problem parameters $\infv$ as input, including geometric descriptions of the domain, boundary conditions, initial conditions, and hydraulic conductivity distributions, and produce corresponding solutions (hydraulic head) $\measv = \forward(\infv)$. However, their limitations become apparent in their inability to easily provide gradients of the simulator's output with respect to its inputs, \textit{i.e.}, $\partial \measv/\partial \infv$. This constraint primarily arises from the complex and optimized nature of these simulators, which are often developed over years by multiple researchers, utilizing legacy programming languages and heavily optimized for forward computations, sometimes with parallel implementations. These characteristics make it challenging to seamlessly integrate these simulators with modern automatic differentiation libraries or require substantial manual intervention to incorporate gradient functionality in them.

One of the important applications utilizing the model gradient computation in hydrology and water resources engineering is the Bayesian inference where, for example, the parameter calibration and associated uncertainty quantification of simulation models are performed within a Bayesian framework \cite{kaipio2006statistical,kitanids2010bayesian}. The inability to perform efficient Bayesian inference with such high-fidelity black-box simulators poses a significant barrier to scientific progress in hydrology~\cite{lee2014large,bui2013computational,ghorbanidehno2020recent}. Bayesian inference, particularly when applied to high-fidelity models, plays a pivotal role in facilitating precise parameter estimation~\cite{chen2018surrogate}, conducting robust uncertainty quantification\cite{jiang2004full}, guiding informed decision-making processes and risk assessment~\cite{wu2011bayesian}, supporting rigorous hypothesis testing, validating complex models, and optimizing experimental designs~\cite{zhang2016adaptive} across a wide spectrum of applications in geophysics\cite{kitanids2010bayesian}. Therefore, the development of specialized inference algorithms tailored to handle the intricacies of such black-box simulators is key to unlocking numerous possibilities in these crucial applications.

Furthermore, in these applications, the parameter to be inferred $\infv$ (the nodal values of hydraulic conductivity) can often be very high-dimensional ($10^4$--$10^6$). This high dimensionality emanates from the fine spatio-temporal discretization required by numerical methods (such as finite element or finite difference) to accurately represent the highly heterogeneous hydraulic conductivity fields commonly found in practice. Current state-of-the-art inference techniques such as Hamiltonian Monte Carlo (HMC)~\cite{duane1987hybrid, Gelman2014}, Langevin Dynamics~\cite{roberts1998optimal}, or variational inference (VI)~\cite{Blei2016VariationalIA} struggle and often fail to converge in such high-dimensional parameter space. 
The difficulty manifests as long mixing times and larger auto-correlations between successive samples of Markov chains \cite{cui2014likelihood,betancourt2017conceptual} for different MCMC-based inference methods. While variational inference has been shown to scale better than MCMC \cite{el2012bayesian,andrle2021invertible}, the scalability to high dimensions is still a challenge. The number of parameters that must be optimized, when approximating posterior distributions, proliferates as the dimensionality of the inverse problem increases \cite{dasgupta2023dimension}. Such scalability issues further constrain the applicability of advanced inference algorithms in practical science and engineering contexts, thereby impeding scientific progress.

In addressing the challenges posed by high-dimensional Bayesian inversion with black-box forward model simulators, there arises a critical need for innovative inference algorithms that can efficiently navigate the complexities of these models while leveraging their black-box nature. Our approach aims to achieve accurate and efficient Bayesian inversion by integrating seamlessly with the intrinsic characteristics of such simulators, all while maintaining computational efficiency.

To tackle this challenge, in this manuscript, we propose a strategy that introduces improvements to traditional black-box variational inference (BBVI) and combines it with deep generative priors. BBVI, initially introduced by Ranganath et al.\ \cite{ranganath2013black}, allows for valuable information extraction from black-box forward models without requiring direct access to their gradients. This capability is crucial for handling complex ``black-box'' simulators efficiently without requiring its gradient. However, it is well known that the gradient obtained using the traditional BBVI algorithm suffers from high variance~\cite{mohamed2020monte}. This problem can be overcome by using more (thousands to tens of thousands of) samples to approximate the gradient. While this may be an acceptable solution strategy for some computer vision and machine learning-based applications, it is unacceptable for PDE-based inverse problems (like the ones considered in this manuscript). This is because each sample means one PDE solve and at each iteration of the optimization of the BBVI algorithm one needs to approximate the gradient and if one needs (tens of) thousands of samples to accurately approximate the true gradient then the total number of samples required could be in millions (since the total number of samples required for performing Bayesian inversion = the number of samples required to approximate the gradient at each iteration $\times$ the number of iterations). This is prohibitively expensive for spatio-temporally distributed parameter estimation applications limiting the direct use of BBVI for such applications in hydrology and water resources engineering.

To overcome this challenge, we propose a novel gradient-correction term to the BBVI gradient. As shown in Section \Cref{sec:results}, this significantly reduces the variance of the gradient estimate and accurately approximates the gradient with a minimal number of samples required. This is particularly promising for PDE-based problems due to its low computational cost. This correction term, however, requires computing finite-difference gradient approximations that scale with the problems' dimensionality. Since many physics-based problems are high-dimensional due to fine spatio-temporal discretization, this eventually increases the total computational cost. To tackle this issue, we concurrently leverage recently proposed generative adversarial network (GAN)-based priors. As demonstrated in studies by Laloy et al.\ \cite{laloy2018training} and Patel et al.\ \cite{patel2021solution}, this data-driven prior enables the inference algorithm to operate within a lower-dimensional latent space of the pre-trained generator of a GAN. This strategic combination of finite difference-based gradient correction and GAN-based prior not only reduces the overall computational cost but also speeds up the inference process, paving the way for more effective scientific analyses and decision-making processes for hydrologists based on the solution of complex high-dimensional Bayesian inverse problems.

Specifically, our contributions are outlined as follows:
\begin{itemize}
    \item We propose a modular methodology that harnesses modified BBVI and GAN-based priors to tackle \textit{high-dimensional} Bayesian inverse problems associated with \textit{black-box forward model simulators} in an efficient manner.
    \item Recognizing the sample inefficiency of traditional BBVI gradients, initially introduced by Ranganath et al.\ \cite{ranganath2013black}, we introduce a novel gradient correction term and sampling strategy. This substantially reduces gradient errors across problems of varying dimensionalities, even with very small batch sizes, resulting in huge computational savings.   
    \item We validate the efficacy of our proposed method through extensive numerical experiments on both synthetic and real-world hydrological datasets. Our approach consistently outperforms traditional Markov Chain Monte Carlo (MCMC) algorithms on both accuracy and efficiency for the same computational budget.
\end{itemize}

The remainder of this paper is organized as follows. \Cref{sec:background} sets up the problem and briefly reviews Bayesian inference, variational inference, and Generative Adversarial Networks (GANs). We introduce Black-box Variational Inference (BBVI) and proposed improvements in \Cref{sec:method}. In \Cref{sec:results}, we apply the proposed algorithm to solve different inverse problems involving synthetic and experimental data. Finally, we conclude in \Cref{sec:conclusion}.

\section{Background}\label{sec:background}

\subsection{Bayesian inference}
We define the forward map as follows:
\begin{equation}\label{eqn:forward_map}
\forward : \infv \mapsto \measv, \quad \infv \in \domaininfv \subseteq \mathbb{R}^{\Ninfv}, \quad \measv \in \domainmeas \subseteq \mathbb{R}^{\Nmeas},
\end{equation}
where $\measv$ represents the response/solution corresponding to input parameters $\infv$ for the given forward model $\forward$. A representative example is predicting hydraulic pressure in groundwater. In this case, the input parameters $\infv$ may include the nodal values of hydraulic conductivity or boundary conditions, and the response/solution $\measv$ represents the nodal values of the hydraulic head. The forward model $\forward$ represents the discretized solution of a boundary-value problem.  However, in many applications, we are interested in subsurface characterization where we want to infer the nodal values of hydraulic conductivity ($\infv$) in the entire domain from sparse and noisy measurements of hydraulic head ($\measv$). This is an ill-posed problem in Hadamard's sense. In this case, this means that the solution either is not unique or does not depend continuously on data. 
Bayesian inference offers a systematic approach to solving such inverse problems while quantifying uncertainty.


Within the Bayesian framework, we model the inferred field and observations as random variables $\infvRV$ and $\measvRV$, respectively. We assume that measurements are corrupted by additive noise, i.e., $\nmeas = \measv + \noise$, where $\noise$ represents the modeling/measurement error and $\pn$ its distribution. We introduce a prior distribution $\priorinfv(\infv)$, which encapsulates our knowledge about $\infvRV$ $\textit{prior}$ to observing $\nmeas$. We also define the likelihood of observing the measurement $\nmeas$ given $\infvRV=\infv$ as $\plike(\nmeas | \infv)$. Applying Bayes' rule yields the posterior distribution of $\infvRV$ given the observed measurement $\nmeas$:
\begin{equation}\label{eqn:bayes}
\postinfv(\infv |\nmeas ) = \frac{\plike(\nmeas|\infv)\priorinfv(\infv)}{p_{\measvRV}(\nmeas)} \propto \pn(\nmeas - \forward(\infv)) \priorinfv(\infv).
\end{equation}
Here, $\pmeas(\nmeas)$ represents the evidence. The likelihood term, $\plike(\nmeas|\infv) = \pn(\nmeas - \forward(\infv))$, incorporates knowledge through the forward operator $\forward$. Statistical/Bayesian inference involves characterizing the posterior distribution by computing the expectation of a quantity of interest (QoI) $s(\infv)$ with respect to this posterior:
\begin{equation}\label{eqn:qoi_post}
\ex{\infv \sim \postinfv(\infv|\nmeas)}{s(\infv)} = \int_{\domaininfv} s(\infv) \postinfv(\infv|\nmeas) d \infv.
\end{equation}
For example, if we are interested in inferring the mean of the posterior distribution, then we set $s(\infv)=\infv$. 

\subsection{Generative Adversarial Networks} \label{subsec:GANs}
To solve high-dimensional Bayesian inverse problems, like the one encountered in surface water depth or subsurface property characterization \cite{forghani2022variational,patel2021gan}, we will leverage recent advancements of deep generative priors in Bayesian inference. Specifically, we will use deep generative adversarial network (GAN)-based priors. Here, we provide a brief overview of GAN before showcasing how we use them in our framework in \Cref{sec:method}.

GANs \cite{goodfellow2014generative} are generative models consisting of two sub-networks: a generator and a discriminator (also known as the critic). GANs are trained \emph{adversarially}: the generator tries to deceive the discriminator while the discriminator tries to distinguish between `\emph{fake}' samples generated from the generator and `\emph{true}' samples available from the target distribution. The generator and critic play an adversarial `\emph{game}' between them to generate new realizations from an underlying distribution, the prior distribution $\priorinfv$ in this case.  Let the generator network $G$, parameterized by $\bm{\theta}$, map the \emph{latent} variable $\lsv \in \domainlsv \subseteq \mathbb{R}^{\Nlsv}$ to the target variable $\infv$, i.e., $G(\cdot, \bm{\theta}) : \domainlsv \to \domaininfv$. Typically, $\lsv$ is sampled from a simple distribution $\plsv$, like the multivariate standard normal distribution.  Moreover, the latent dimension $\Nlsv$ is much smaller than the ambient dimension $\Ninfv$, i.e., $\Nlsv \ll \Ninfv$. Thus, GANs are endowed with dimension reduction capabilities and the generator $G$ maps the low-dimensional latent space to the high-dimensional ambient space. On the other hand, the discriminator $D$, parameterized by $\bm{\phi}$ such that $D(\cdot, \bm{\phi}) : \domaininfv \to \mathbb{R}$, tries to differentiate between realizations drawn from $\priorinfv$ and those generated by the generator. 
	
The parameters $\bm{\theta}$ and $\bm{\phi}$ of the generator and the discriminator networks, respectively, are obtained through the min-max optimization of an appropriate loss function, say $\mathcal{L}_{\mathrm{GAN}}$, i.e.
\begin{equation}\label{eq:GAN-minmax}
    (\bm{\theta}^*, \bm{\phi}^*) = \amin_{\bm{\theta}} \Big( \amax_{\bm{\phi}} \mathcal{L}_{\mathrm{GAN}}(\bm{\theta}, \bm{\phi}) \Big). 
\end{equation}
Different types of GANs will use different loss functions $\mathcal{L}_{\mathrm{GAN}}$; interested readers may refer to~\cite{hong2019generative,yi2019generative,jabbar2021survey} for an overview. It is important to note that training a GAN requires realizations of $\priorinfv$. Therefore, we assume that $n_{\mathrm{data}}$ independent and identically distributed (iid) realizations of $\infv$ from $\priorinfv$ are available, which we herein denote using  $\mathcal{S} = \left\{ \infv^{(i)} \right\}_{i=1}^{n_\mathrm{data}}$ and refer to $\mathcal{S}$ as the prior dataset.

\subsection{Variational Inference}\label{sec:variational_inference}
In typical inverse problems encountered in subsurface characterization, the dimensionality ($\Ninfv$) of the parameter vector $\infv$ is very high, like of the order of $10^3$--$10^6$. The reason is that fine spatio-temporal resolution is required to resolve highly heterogeneous subsurface fields.  For such high-dimensional problems, computing the denominator of \Cref{eqn:bayes} requires computing high-dimensional integral over $\Ninfv$-dimensional space, which is intractable for practical problems. Furthermore, once the posterior is obtained, computing posterior QoIs using \Cref{eqn:qoi_post} is also intractable for the same reasons.

Various techniques have been developed to overcome this challenge of high-dimensional integration in Bayesian inference. Broadly speaking, these techniques can be classified as (1) Sampling/Markov-chain Monte Carlo (MCMC)-based techniques and (2) Approximation/Variational inference-based techniques. While MCMC-based techniques provide helpful theoretical convergence guarantees and unbiased estimates, they suffer from slow convergence and, for many high-dimensional practical problems, require an unacceptably large number of samples rendering it impractical.

Variational inference (VI), on the other hand, offers an elegant solution for Bayesian inference. It sidesteps the problem of high-dimensional integration (and hence intractable denominator---evidence term) by directly approximating the posterior distribution with a tractable variational distribution. In VI, we define a variational family of distributions $\qvar(\infv)$ and determine the optimal values of variational parameters $\varparam^*$ such that the variational distribution closely approximates the true posterior distribution. For example, if we chose $\qvar(\infv)$ to be a Gaussian distribution, i.e., $\qvar(\infv) = \mathcal{N}(\infv; \varmean, \bm{\Sigma})$, then the variational parameters are the mean vector $\varmean$ and the covariance matrix $\bm{\Sigma}$, i.e., $\varparam = [\varmean, \bm{\Sigma}]$. The goal of VI in this case is then to find the values of $\varmean$ and $\bm{\Sigma}$ such that the variational distribution parameterized with these parameters $\qvar(\infv)$ is close to the target posterior distribution. This ``closeness'' is typically defined via a divergence measure $d$ between the true posterior distribution $\postinfv(\infv|\nmeas)$ and the variational distribution $\qvar(\infv)$:
\begin{equation}\label{eq:var_inf_divergence}
    \varparam^* = \amin_{\varparam}{\;d\left(\qvar(\infv) \| \postinfv(\infv | \nmeas)\right)}
\end{equation}
The Kullback-Leibler (KL) divergence is a popular choice for $d$, but other divergence measures have also been used~\cite{dhaka2021challenges}. Thus, variational Bayesian inference converts the problem of posterior sampling into an equivalent optimization problem. Once $\varparam^*$ has been determined, $q_{\varparam^*}(\infv)$ serves as an approximation to $\postinfv(\infv|\nmeas)$ and can be repeatedly sampled without additional likelihood evaluations to obtain as many posterior samples as required --- unlike MCMC-based methods. As a result, variational Bayesian inference can be a computationally efficient alternative to MCMC sampling. The performance of variational Bayesian inference relies on the \emph{a priori} chosen parameterized family of distribution $\qvar(\infv)$ being capable of approximating the posterior distributions, which can have a complex shape. This approximation may be difficult to achieve using standard distribution families like mixture models. Moreover, the computational effort of the optimization problem in \Cref{eq:var_inf_divergence} increases as the dimension of $\varparam$ increases.

Unfortunately, finding $\varparam^*$ by directly optimizing \Cref{eq:var_inf_divergence} is impossible because computing the divergence (objective function) itself requires the very posterior ($\postinfv(\infv|\nmeas)$) we are trying to approximate.
 Hence, instead, an evidence lower bound (ELBO) of the above divergence is computed and is maximized to find the optimal variational parameters. For example, while using KL divergence in \Cref{eq:var_inf_divergence} we can find the optimal variational parameters by maximizing the following ELBO
\begin{equation}\label{eq:elbo}
    \varparam^* = \amax_{\varparam} \mathcal{L}(\varparam), \qquad\qquad\text{where }\mathcal{L}(\varparam) = \text{ELBO} =  \ex{\qvar}{\log p(\infv, \nmeas) - \log \qvar(\infv)}.   
 \end{equation}
 Here $p(\infv, \nmeas) = p(\nmeas|\infv)p(\infv) = \pn(\nmeas - \forward(\infv))\priorinfv(\infv)$. For a detailed derivation of an ELBO from \Cref{eq:var_inf_divergence} and other relevant information regarding variational inference, see \cite{Blei2016VariationalIA}.

We acknowledge that the Laplace approximation \cite{mackay2003information} or so-called quasi-linear approach \cite{kitanidis1995quasi} is another widely-used method that transforms the inference problem into an optimization problem. Specifically, Laplace approximation involves creating a local Gaussian approximation of the posterior centered on the MAP (maximum-a-posteriori) point and spread with inverse Fisher information, i.e.,   inverse of Hessian of the log posterior. While this method is relatively simple and direct, it requires computing derivatives through the forward map and assumes that the posterior distribution is highly concentrated around a single mode.  By contrast, the BBVI method we use here is more versatile. By minimizing the KL divergence between the variational distribution and the target distribution, BBVI can better approximate the entire posterior distribution.   


\subsection{Black-box Variational Inference (BBVI)}\label{sec:bbvi}
Variational inference (VI) in Bayesian inference involves optimizing the evidence lower bound (ELBO) (\Cref{eq:elbo}). This involves computing the gradient of ELBO with respect to the variational parameters,  $\nabla_{\varparam} \mathcal{L}$, and updating the variational parameters with gradient ascent.

However, traditional VI methods face significant challenges for black-box simulators. 
To address this, we turn to black-box variational inference (BBVI), initially introduced by Ranganath et al.\ \cite{ranganath2013black} for latent variable models, and adapt it for physics-based inverse problems. BBVI allows for inference without the need to differentiate through the forward model.

The core idea of the BBVI is to do integration by parts of the gradient equation of the ELBO. This results in the following BBVI gradient:
\begin{equation}\label{eq:bbvi_gradient}
    \gbbvi = \mathbb{E}_{\infv \sim \qvar(\infv)}{\scoreinfv \Big\{\log \priorinfv(\infv) + \log \pn^{\text{like}}(\nmeas - \forward(\infv)) - \log\qvar(\infv) \Big\}}
\end{equation}
The detailed derivation of this equation is provided in \Cref{app:bbvi_gradient}.

Notice that this gradient computation does not require direct access to derivatives of the forward model $\forward$, making it suitable for black-box scenarios. Thus, with BBVI the gradient of the expectation (in \Cref{eq:elbo}) is converted to the expectation of the gradient (in \Cref{eq:bbvi_gradient}). We approximate this expectation via Monte Carlo (MC)-based sampling, as follows:
\begin{equation}\label{eq:bbvi_gradient_mc}
    \gbbvi \approx \frac{1}{N} \sum_{i=1}^N {\nabla_{\varparam} \log q(\infv_i) \Big\{\log \priorinfv(\infv_i) + \log \pn^{\text{like}}(\nmeas - \forward(\infv_i)) - \log\qvar(\infv_i) \Big\}}, \qquad \infv_i \sim \qvar(\infv)
\end{equation}
where $N$ is the batch size, i.e., the number of samples to approximate the expectation in \Cref{eq:bbvi_gradient}.

It is worth noting that the approach employed in deriving the BBVI gradient, known as the ``log-derivative trick,'' finds applications across various machine learning contexts under different names, such as REINFORCE in reinforcement learning \cite{williams1992simple} and the likelihood ratio method \cite{glynn1990likelihood}. The central idea is approximating the gradient of the expectation as the expectation of the gradient \cite{mohamed2020monte}.

\section{Improved BBVI for High-Dimensional Physics-based Bayesian Inversion}\label{sec:method}

The effectiveness of the Black-Box Variational Inference (BBVI) gradient estimator for the Evidence Lower Bound, as shown in \Cref{eq:bbvi_gradient}, is well-recognized, yet it is also known to suffer from high variance \cite{mohamed2020monte, locatello2018boosting, ranganath2016hierarchical, ruiz2016overdispersed}. This high variance characteristic necessitates a substantial (hundreds to thousands) number of samples ($N$) to achieve gradients with acceptable accuracy.  In the context of high-dimensional physics-based inverse problems, this poses a significant challenge as it demands solving many computationally intensive Partial Differential Equations (PDEs) at each optimization iteration. Consequently, this leads to substantial computational overhead as the total number of PDE solves required = batch size ($N$) $\times$ number of iterations. For typical BBVI problems, the batch size could be $\mathcal{O}(10^2-10^3)$ and the number of iterations could be $\mathcal{O}(10^3)$, which thus leads to $\mathcal{O}(10^5-10^6)$ PDE solves. This is one of the main reasons impeding the practical adoption of BBVI for PDE-based Bayesian inversion tasks.

The limitations of BBVI in this domain highlight the critical need for strategies to mitigate its computational burden and enhance its scalability for high-dimensional problems. Addressing these challenges improves the efficiency of Bayesian inference and expands the applicability of sophisticated simulation tools in tackling real-world scientific and engineering challenges. In the subsequent sections, we present novel approaches and optimizations tailored to alleviate the computational demands of BBVI in high-dimensional physics-based Bayesian inversion, paving the way for more accessible and efficient probabilistic inference in complex systems.

\subsection{Gradient correction}\label{sec:gradient_correction}
By exploiting the structure of the assumed variational distribution, we can estimate this gradient more accurately by reducing the variance. We do this by first assuming the variational distribution to be multivariate Gaussian, i.e., $\qvar(\infv) = \mathcal{N}(\infv; \varmean, \bm{I}\varvar)$ with $\varparam = [\varmean, \vargamma]$; where, $\infv, \varmean, \vargamma\in\Ninfv$, $\vargamma = [\gamma_i=\log(\sigma_i)]_{i=1}^\Ninfv$ and $\bm{I}\varvar$ indicates covariance matrix with non-zero diagonal entries $\sigma_i^2$ and zero off-diagonal entries. Further, we introduce finite difference gradient correction term (and a special sampling strategy complementing this).   

Let $l(\infv) = \log \priorinfv(\infv) + \log \pn^{\text{like}}(\nmeas - \forward(\infv)) - \logqvar(\infv)$. We can now rewrite \Cref{eq:bbvi_gradient} as
\begin{equation}\label{eq:grad_fd_bbvi}
\gbbvi = \underset{{\qvar(\infv)}}{\mathbb{E}}\big[\scoreinfv \{l(\infv) - \lfd(\varparam)^T(\infv - \varparam)\}\big]
+ \underset{\qvar(\infv)}{\mathbb{E}}\big[\scoreinfv {\lfd(\varparam)^T(\infv - \varparam)}\big],
\end{equation}
where $\lfd(\varparam)$ represents a finite difference approximation of the derivative of $l(\varparam)$. Notably, the computation of $\lfd(\varparam)$ does not require differentiation through the forward model, making it computationally tractable using standard finite difference schemes such as central differences. To understand the effect of this correction term, let us first focus on $\varparam = \varmean$. With this~\Cref{eq:grad_fd_bbvi} simplifies to
\begin{equation}\label{eq:grad_fd_bbvi_mean} 
    \gbbvimean = \ex{\qvar(\infv)}{\nabla_{\varmean} \logqvar(\infv) \{l(\infv) - \lfd(\varmean)^T(\infv - \varmean)\}} + \lfd(\varmean).  
\end{equation}
The detailed derivation of \Cref{eq:grad_fd_bbvi_mean} is provided in \Cref{app:grad_fd_bbvi_mean}. Here, since the second term is independent of $\infv$ it has effectively zero variance, and it approximates the gradient of the ELBO quite accurately, whereas the first term acts as an error correction term. In practice, the expectation in \Cref{eq:grad_fd_bbvi_mean} is approximated with MC-sampling.
\begin{equation}\label{eq:grad_fd_bbvi_mean_mc} 
    \gbbvimean \approx \frac{1}{N} \sum_{i=1}^N [\nabla_{\varmean} \logqvar(\infv_i) \{l(\infv_i) - \lfd(\varmean)^T(\infv_i - \varmean)\} + \lfd(\varmean)], \qquad \infv_i \sim \qvar(\infv).  
\end{equation}

Next, with $\varparam = \vargamma$, \Cref{eq:grad_fd_bbvi} simplifies to
\begin{equation}\label{eq:grad_fd_bbvi_gamma}
    \gbbvigamma =  \ex{\qvar(\infv)}{\nabla_{\vargamma} \logqvar(\infv) \{l(\infv) - \lfd(\vargamma)^T(\infv - \vargamma)\}}. 
\end{equation}
The detailed derivation of \Cref{eq:grad_fd_bbvi_gamma} is provided in \Cref{app:grad_fd_bbvi_gamma}. Here, the term $l'_{FD}(\vargamma)^T(\infv - \vargamma)$ acts as a control variate reducing the effective variance of the BBVI gradient. Again the expectation in \Cref{eq:grad_fd_bbvi_gamma} is approximated with Monte Carlo (MC) sampling as follows:
\begin{equation}\label{eq:grad_fd_bbvi_gamma_mc}
    \gbbvigamma \approx \frac{1}{N} \sum_{i=1}^N [\nabla_{\vargamma} \logqvar(\infv_i) \{l(\infv_i) - \lfd(\vargamma)^T(\infv_i - \vargamma)\}], \qquad \infv_i \sim \qvar(\infv).  
\end{equation}
Because of its reduced variance both \Cref{eq:grad_fd_bbvi_mean} and \Cref{eq:grad_fd_bbvi_gamma} can approximate the true gradient with much fewer samples compared to the gradient estimate shown in \Cref{eq:bbvi_gradient}. This is shown numerically in  \Cref{sec:results} where our proposed gradient estimate incurs orders of magnitude less error than traditional BBVI gradient at all batch sizes and problem dimensions.


\subsection{Deep Generative Prior}\label{sec:deep_generative_prior}
While the finite difference correction term introduced in \Cref{sec:gradient_correction} significantly enhances gradient accuracy, its computational cost scales with the problem's dimensionality. In high-dimensional physics-based inverse problems, this computational cost can be considerable. 
To overcome this challenge, we turn to recent developments of GAN-based priors \cite{laloy2018training, patel2019bayesian} to reduce the dimensionality of the inferred field and as a result that of the variational parameters.

GAN-priors offer a sample-based approach that re-formulates the posterior distribution $\postinfv(\infv|\nmeas)$ within a lower-dimensional latent space, spanned by the latent variable $\lsv$, derived from a pre-trained GAN generator. Although GAN-priors have conventionally been coupled with MCMC methods, they can seamlessly integrate with Variational Inference techniques. This integration is achieved by defining an appropriate variational distribution in generator's latent space $\qvar(\lsv)$ and optimizing the corresponding variational parameters $\varparam$ to maximize the associated ELBO. This significantly reduces the complexity of the problem as the dimension of the variational parameter $\Nvar$ directly depends upon the dimension of the inferred parameter, and since with GAN-prior our inferred parameter is $\lsv$, which is of much smaller dimension than $\infv$, (i.e., $\Nlsv \ll \Ninfv$), the overall dimension of $\Nvar$ is reduced drastically. This, in turn, helps with faster convergence and a relatively easier optimization process with improved computational and memory efficiency.

We note that a recent investigation \cite{dasgupta2023dimension} successfully incorporated GAN-priors within a VI framework in what was termed a ``white-box'' setting. In contrast, our proposed methodology confronts the challenges posed by the ``black-box'' setting. By leveraging GAN-priors' strengths within a VI context, we navigate the complexities of high-dimensional inference problems with computational efficiency and robustness, thereby advancing the state-of-the-art in probabilistic inference for complex systems.

For learning the prior $\priorinfv(\infv)$ from data, we select to use Wasserstein GAN with Gradient Penalty (WGAN-GP) \cite{arjovsky2017wasserstein,gulrajani2017improved} because of its stable training property. For a WGAN-GP, the loss function $\mathcal{L}_{\mathrm{GAN}}$ is given as
\begin{equation}
    \mathcal{L}_{\mathrm{GAN}}(\thetaa, \phii) = \ex{\infv \sim \priorinfv}{D(\infv, \phii)} - \ex{\lsv \sim \priorlsv}{D(\bm{G}(\lsv, \thetaa), \phii)},
\end{equation}
and the min-max optimization problem in \Cref{eq:GAN-minmax} is solved under the constraint that $D(\lsv, \phii)$ lies in the space of 1-Lipschitz functions. This constraint is satisfied by enforcing a soft penalty on the gradients of the critic $D$ with respect to $\lsv$ \cite{gulrajani2017improved}. The resulting maximization problem that is solved to optimize the parameters of the discriminator is
\begin{equation}\label{eq:wgan-gp}
	\phii^* = \amax_{\phii} \mathcal{L}_{\mathrm{GAN}}(\thetaa, \phii) -  \alpha  \ex{\tilde{\infv} \sim \mathrm{p}_{\tilde{\bm{X}}}(\tilde{\infv})}{( \lVert \nabla_{\tilde{\infv}} D(\tilde{\infv}, \phii) \rVert_2 -1)^2},
\end{equation}

where $\alpha$ is the gradient penalty parameter, and $\mathrm{p}_{\tilde{\bm{X}}}(\tilde{\infv})$ is the uniform distribution over the straight line joining two pairs of points sampled from $\priorinfv$ and the pushforward of $\priorlsv$ by $\bm{G}$ (i.e. the distribution induced by the ``fake'' samples generated by the generator), respectively. The loss function in \Cref{eq:wgan-gp} minimizes the Wasserstein-1 distance between $\priorinfv$ and the pushforward distribution of $\priorlsv$ due to $\bm{G}$~\cite{patel2021gan}. 

Now, let $\bm{G}^*$ denote the generator $\bm{G}$ with optimally chosen parameters $\thetaa^*$. For a perfectly trained generator $\bm{G}^*$, 
\begin{equation}\label{eq:wganprior}
    \ex{\infv \sim \priorinfv}{m(\infv)} = \ex{\lsv \sim \priorlsv}{m (\bm{G}^*(\lsv))} \quad  \forall \; m \in C_b(\domaininfv),
\end{equation}
where $C_b(\cdot)$ is the space of continuously bounded functions.  
\Cref{eqn:qoi_post,eq:wganprior} can be combined to compute
\begin{equation}\label{eq:modpoststats}
    \ex{\infv \sim \postinfv(\infv|\nmeas)}{s(\infv)} = \ex{\lsv \sim \postlsv(\lsv|\nmeas)}{s (\bm{G}^*(\lsv))} \quad \forall \; s \in C_b(\domaininfv),
\end{equation}
by choosing 
\begin{equation}
    m(\lsv) = \frac{s(\lsv)\plike(\nmeas \vert \lsv)}{p_\measvRV(\nmeas)},
\end{equation}
where 
\begin{equation}\label{eq:latent_posterior}
    \postlsv(\lsv|\nmeas) = \frac{\plike(\nmeas \vert \lsv) \priorlsv(\lsv)}{p_\measvRV(\nmeas)}
\end{equation}
is the posterior distribution of the latent variable $\lsv$.

Next, to approximate this posterior distribution with the proposed improved BBVI scheme, we directly approximate $\postlsv(\lsv|\nmeas)$ with variational distribution $\qvar(\lsv)$ and maximize the ELBO as indicated in \Cref{eq:elbo}, albeit in $\lsv$-space with $\infv = \bm{G}^*(\lsv)$. Similarly, we compute the gradient of this ELBO with the gradient correction term as shown in \Cref{eq:grad_fd_bbvi} with $\infv = \bm{G}^*({\lsv})$. As mentioned before since the dimensionality of the $\lsv$ is much smaller than $\infv$, computation of $\lfd$ is much cheaper thus alleviating the issue of high computation cost raised by the introduction of the gradient correction term.

\subsection{Control Variate}\label{eq:cv}
As previously mentioned, the Monte Carlo (MC) estimate of the BBVI gradient (\Cref{eq:bbvi_gradient_mc}) suffers from high variance. The gradient correction term introduced in \Cref{sec:gradient_correction} helps to reduce this variance. Another classical technique to reduce variance is the use of control variates \cite{ross2022simulation}. This technique works by replacing the function whose expectation is being approximated by MC sampling with another function that has the same expectation but lower variance.

In our specific example, we aim to approximate the expectation of the function \( f(\infv) = \scoreinfv l(\infv) \) using MC sampling in \Cref{eq:bbvi_gradient_mc}. As suggested by \cite{ranganath2013black}, we can replace this with the function \( \hat{f}(\infv) = f(\infv) - a^* h(\infv) \), where \( a^* > 0 \) is a scalar and the function \( h(\infv) = \scoreinfv \). Note that \( \ex{\infv}{\hat{f}(\infv)} = \ex{\infv}{f(\infv)} \) because \( \ex{\infv}{h(\infv)} = 0 \). Moreover, the scalar \( a^* \) is chosen such that \( \text{Var}(\hat{f}(\infv)) < \text{Var}(f(\infv)) \). Specifically, as advocated in \cite{ranganath2013black}, setting \( a^* = \text{Cov}(f(\infv), h(\infv)) / \text{Var}(h(\infv)) \) achieves the desired variance reduction, resulting in the following expression for the BBVI gradient with control variate correction:

\begin{align}\label{eq:grad_bbvi_cv_mc}
    \gbbvimean \approx \frac{1}{N} \sum_{i=1}^N \left[\nabla_{\varmean} \logqvar(\infv_i) \{l(\infv_i) - a^*\} \right], \qquad \infv_i \sim \qvar(\infv).
\end{align}

Here, we combine this classical control variate idea used in many previous studies \cite{ranganath2013black, ruiz2016overdispersed} with the gradient correction term introduced above to further reduce the variance in gradient estimates. This leads to following modified equation for \Cref{eq:grad_fd_bbvi_mean}
\begin{align}\label{eq:grad_bbvi_fd_cv_mean}
    \gbbvimean = \ex{\qvar(\infv)}{\nabla_{\varmean} \logqvar(\infv) \{l(\infv) - \lfd(\varmean)^T(\infv - \varmean) - a^*\}} + \lfd(\varmean).
\end{align}
Again the expectation in the above equation is approximated with MC sampling as below
\begin{align}\label{eq:grad_bbvi_fd_cv_mean_mc}
    \gbbvimean \approx \frac{1}{N} \sum_{i=1}^N \left[\nabla_{\varmean} \logqvar(\infv_i) \{l(\infv_i) - \lfd(\varmean)^T(\infv_i - \varmean) - a^*\} + \lfd(\varmean)\right], \qquad \infv_i \sim \qvar(\infv).
\end{align}

\subsection{Sampling Strategy}\label{sec:sampling} 
Our proposed finite difference corrected gradient in \Cref{eq:grad_fd_bbvi_mean,eq:grad_fd_bbvi_gamma} assumes that the variational distribution $\qvar$ is Gaussian. Moreover, the expectation in these equations is typically approximated with a Monte Carlo sum. The inherent reason for the variance in gradient estimates is the randomness introduced during this approximation of expectation with a Monte Carlo sum. So, if we can remove/restrict this randomness then we can reduce this variance, which in turn could help us approximate the gradient with very few samples.

Since, in \Cref{eq:grad_fd_bbvi_mean,eq:grad_fd_bbvi_gamma} the variational distribution is assumed (Gaussian), we can exploit the structure of this assumed variational distribution to reduce the effective variance. Specifically, we re-parameterize samples from Gaussian using a standard normal distribution as $\lsv = \bxi \odot \varsig + \varmean$ with $\bxi \sim \mathcal{N}(\bm{0}, \bm{I})$. The set $\{\bxi\}_{i=1}^N$ can be obtained through various methods to approximate the expectation in the gradient. Here, we explore three strategies: (i) Normal: drawing $N$ points from a normal distribution, (ii) Symmetric Normal: sampling $N/2$ points from a normal distribution and selecting the remaining $N/2$ points by changing the sign of the first $N/2$ points, (iii) Non-uniform Deterministic: an importance sampling strategy with uniform weights but a non-uniform distribution of points. These points are distributed such that their spacing is inversely proportional to the normal or Gaussian distribution.

\section{Results}\label{sec:results}

In this section, we provide numerical results demonstrating the effectiveness of the proposed improved BBVI method for different problems. These can be classified based on the following criteria,
\begin{enumerate}
    \item Inverse problem: we consider the initial condition inversion problem and the permeability inversion problem in the context of hydraulic tomography.
    \item Problem dimensionality: we consider problems with varying dimensionality ranging from 2 to 3200.
    \item Prior distribution: we consider two different priors: Gaussian and GAN-based.
    \item  Likelihood distribution: we consider two different scenarios commonly encountered in practice while solving inference problems: 
    \begin{enumerate}
        \item The likelihood distribution (Gaussian $\mathcal{N}(\bm{0}, \sigma^2\bm{I})$) and its parameters ($\sigma$) are known. This corresponds to the inverse heat conduction problem for the initial temperature distribution (\Cref{sec:init_cond}).
        
        \item The likelihood distribution is not known and must be guessed, which corresponds to a real-world experimental situation wherein the underlying noise model is completely unknown. This refers to the hydraulic tomography problem (\Cref{sec:tomo}) in this manuscript, where the measurement is obtained from a laboratory experiment.
    \end{enumerate}    
\end{enumerate}

Whenever possible, we use a Markov Chain Monte Carlo (MCMC) algorithm as a baseline method to compare (both qualitatively and quantitatively) the relative performance of the proposed method. While Hamiltonian Monte Carlo (HMC), and VI are efficient inference algorithms, they are not amenable to black-box forward models and hence are not considered here as a baseline. All numerical experiments were conducted on a desktop with 32 GB RAM and RTX3090 GPU.

\subsection{1D Pedagogical toy problem}\label{sec:1dtoy}
We present an illustrative pedagogical example to showcase the application of the proposed improved BBVI in a one-dimensional (1D) setting, emphasizing visualization for clarity. In this example, both the prior and likelihood distributions are modeled as Gaussian distributions, while the forward model $f(x) = 0.2(x-2)^3 \sin(x-2)$ introduces non-linearity, leading to a non-convex posterior distribution. Specifically, we set the prior and likelihood distributions as $\mathcal{N}(0, 1)$ and choose the observation as $\tilde{y}=2$. To compute accurate posterior statistics, we utilize a Monte Carlo estimate with one million samples. For comparison purposes, we select baseline methods that do not require the gradient of the forward model and, hence, are amenable to black-box solvers. One baseline is the vanilla MCMC method, and another is the least-square/quadratic approximation approach. The term ``least-square approximation'' refers to fitting the logarithm of the posterior using three points in a least-square sense, where the central point approximates the mean and the two side points are one standard deviation away from the central point. Note that the Laplace approximation method is not compatible with the black-box forward models as it requires computing derivatives. We include it here nonetheless since it is one of the popular methods for physics-based Bayesian inversion, where the posterior is approximated with a Gaussian around the local MAP point.
\begin{figure}[htbp]
    \centering
    \includegraphics[width=0.75\textwidth]{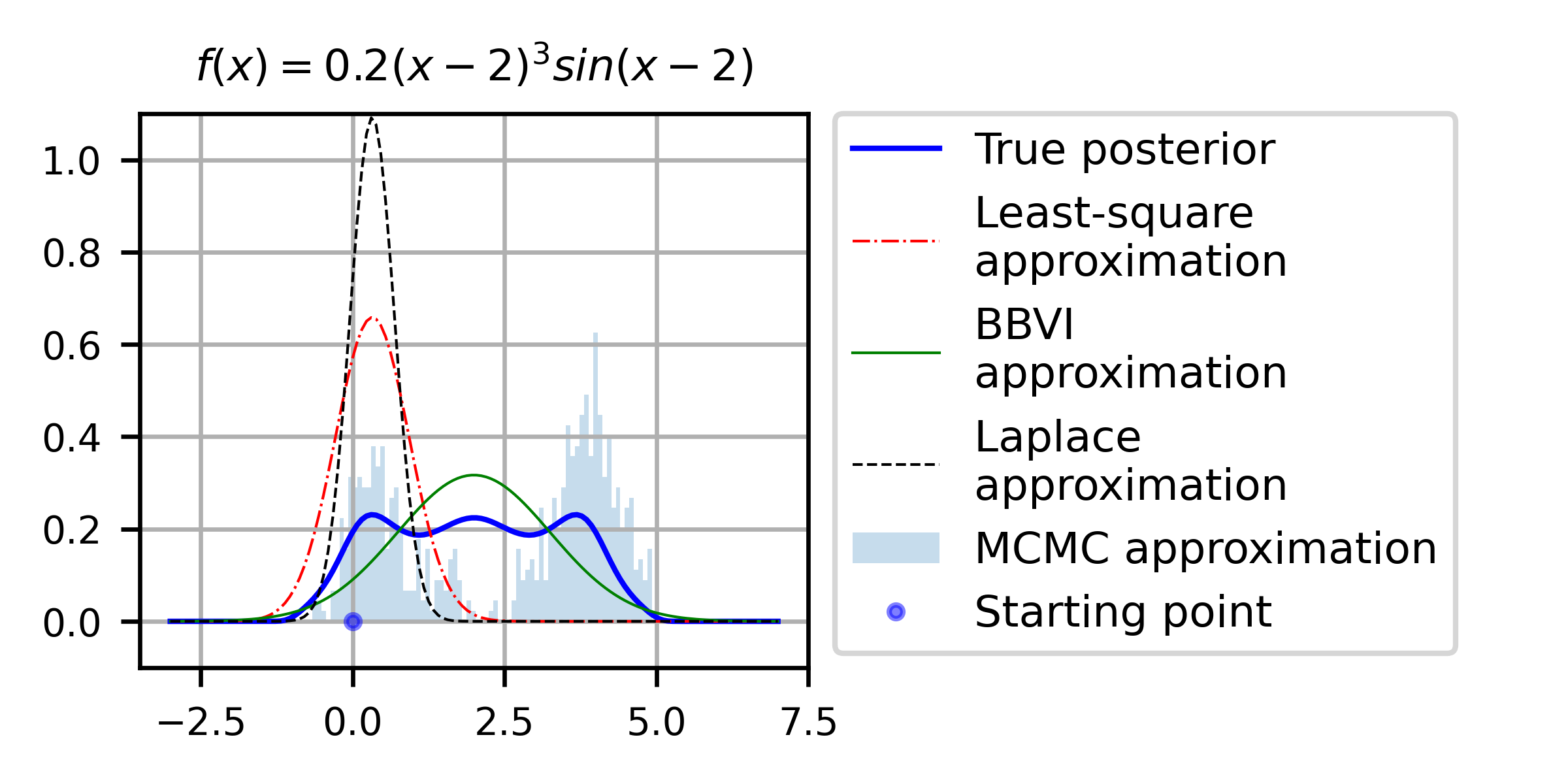}
    \caption{1D pedagogical example: visual comparison of proposed improved BBVI with Laplace approximation, least-square approximation, and MCMC for a non-linear forward model $f(x) = 0.2 (x-2)^3 \sin(x-2)$ with Gaussian prior and likelihood. }
    \label{fig:1d_visualization}
\end{figure}

\Cref{fig:1d_visualization} compares  BBVI with the Laplace approximation, the quadratic approximation, and the MCMC method for the non-linear forward model.  As can be seen from this figure, both the Laplace and least-square approximation methods locally approximate the posterior but they are determined based on the initial guess (marked with Blue circle). In contrast, the BBVI method is robust to the initialization. Moreover, since its objective function is to minimize the KL divergence between the true posterior and the variational distribution (Gaussian in this example), it finds the Gaussian distribution that maximally covers the target density. MCMC does a reasonable job covering most of the regions of the target density, but it fails to capture the true density for the given fixed compute budget.
\begin{figure}[htbp]
    \centering
    \includegraphics[width=0.8\textwidth]{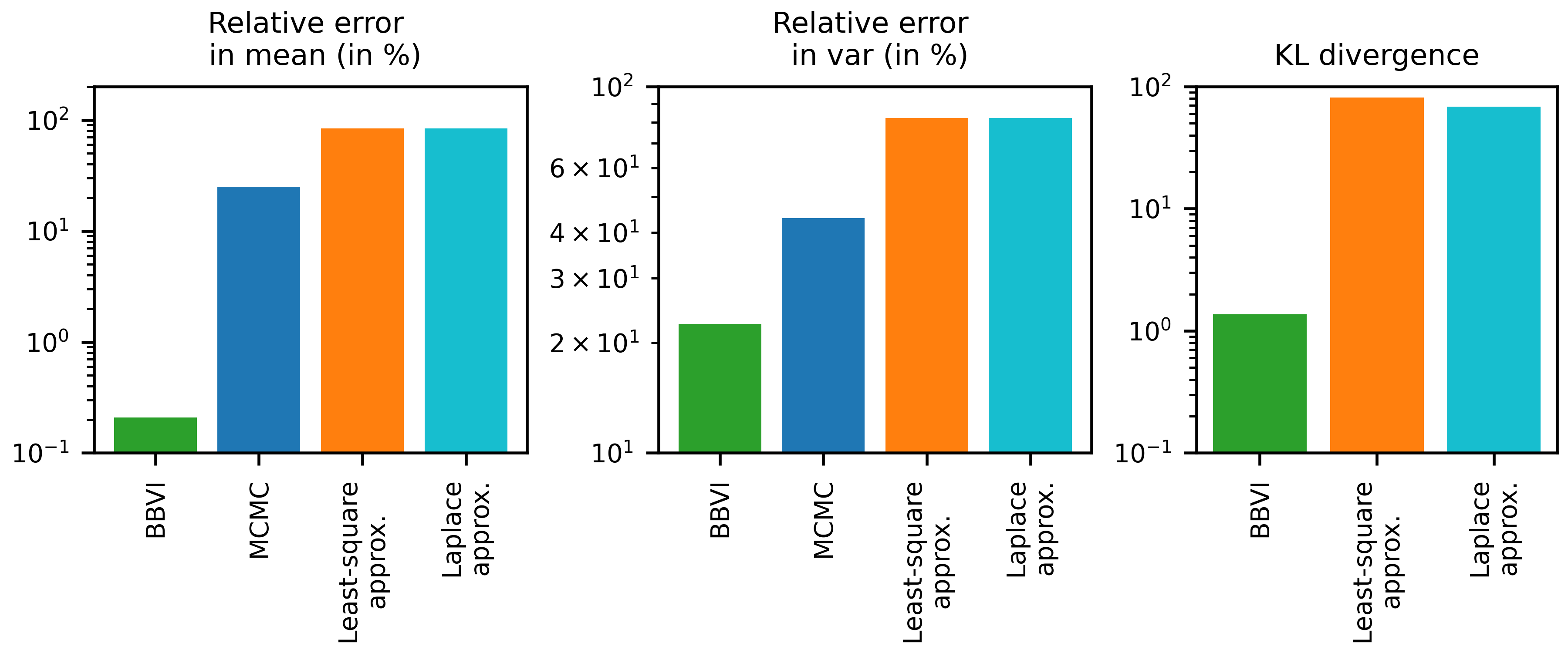}
    \caption{1D pedagogical example: quantitative comparison of BBVI with Laplace approximation, quadratic approximation, and MCMC.}
    \label{fig:1d_errorbar}
\end{figure}
\Cref{fig:1d_errorbar} provides quantitative comparisons of these methods for this example. The results depicted in \Cref{fig:1d_errorbar} 
demonstrate the superior performance of BBVI over the other methods in this simple 1D toy problem with a multi-modal posterior distribution. Notably, BBVI exhibits a broader exploration of the posterior distribution and tends to match the conditional mean. In contrast, the Laplace and quadratic approximation methods focus on specific modes, leading to higher relative errors in mean and variance, as well as higher KL-divergence between the target and approximated distributions. Consequently, BBVI demonstrates much smaller errors and KL divergence values compared to these local approximation methods. While MCMC does a reasonable job for a sufficiently large computing budget, it still lags BBVI for this example. It is important to highlight that while we have utilized a Gaussian distribution as our variational family in this example, more expressive variational distributions can be chosen to closely capture the target density's characteristics, potentially yielding further improvements in quantitative metrics.

\subsection{Bayesian Inversion with Conjugate Priors}\label{sec:conjugate_prior}
\begin{figure}[htbp]
\centering
\includegraphics[width=\textwidth]{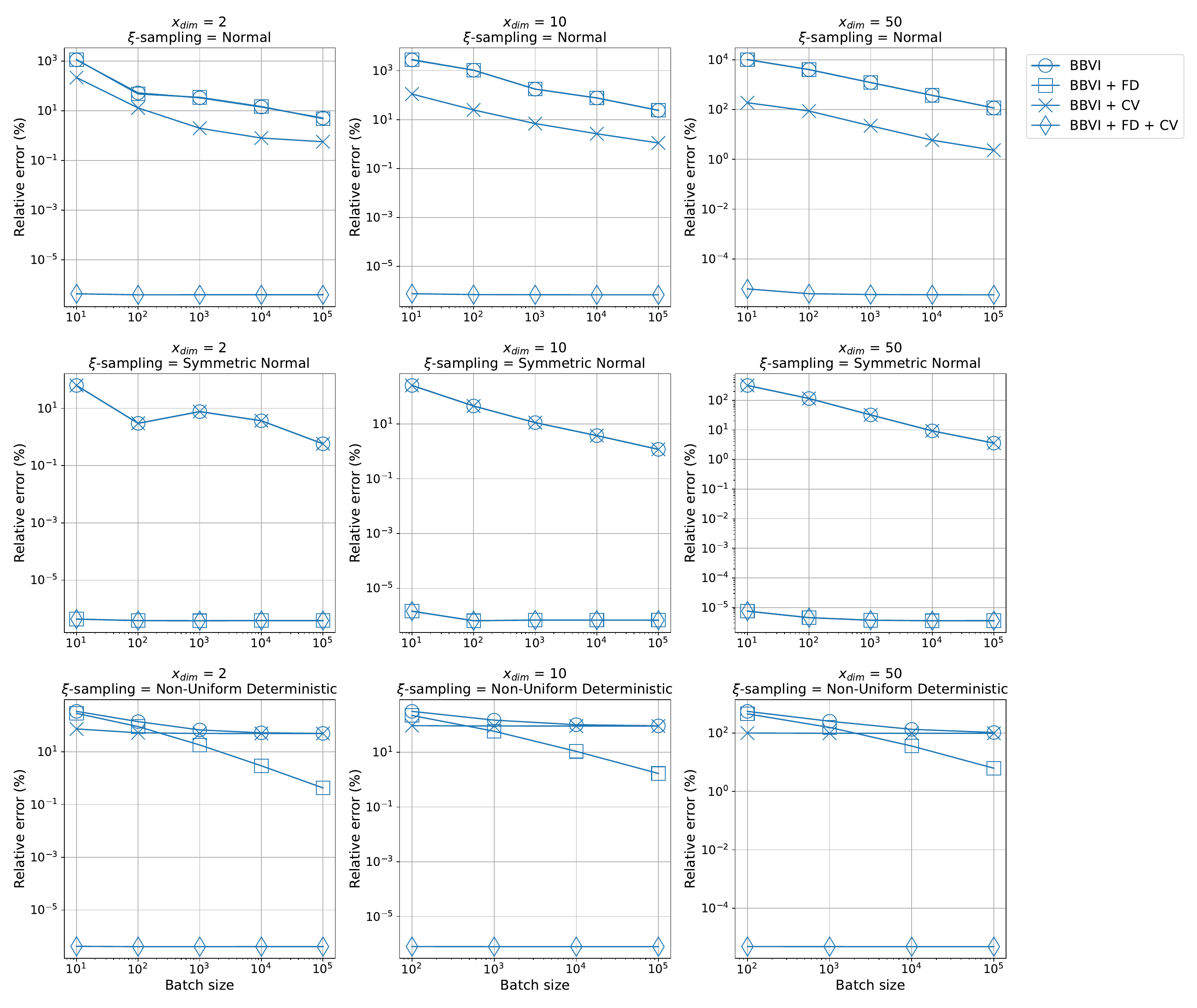}
\caption{Relative error in gradient computation as a function of batch size ($N$). Each row represents a different sampling scheme, and each column represents the problem dimension. Different colors in each subplot indicate different evaluation points for the gradient, and various markers represent different gradient estimates. Circle mark represents vanilla BBVI gradient (BBVI: \Cref{eq:bbvi_gradient_mc}); square represents BBVI gradient with FD gradient correction (BBVI+FD: \Cref{eq:grad_fd_bbvi_mean_mc}); cross mark indicates BBVI gradient with CV correction (BBVI+CV: \Cref{eq:grad_bbvi_cv_mc}); diamond denotes BBVI gradient with FD gradient and CV correction (BBVI+FD+CV: \Cref{eq:grad_bbvi_fd_cv_mean_mc}).}
\label{fig:grad_error_cvg}
\end{figure}

We delve into a Bayesian inverse problem characterized by Gaussian prior and Gaussian likelihood distributions, leading to an analytically tractable Gaussian posterior. This controlled setting allows us to systematically analyze different aspects of the proposed algorithm. Our approach involves approximating this Gaussian posterior using a Gaussian variational distribution, $\qvar(\infv) = \mathcal{N}(\infv; \varmean, \bm{I}\varvar)$ with $\varparam = [\varmean, \vargamma]$; where, $\infv, \varmean, \vargamma\in\Ninfv$, $\vargamma = [\gamma_i=\log(\sigma_i)]_{i=1}^\Ninfv$ as indicated in \Cref{sec:gradient_correction}. We explore problems across various dimensionalities ($\Ninfv=2, 10, 50$) to understand the behavior and scalability of our method. Furthermore, we analyze different sampling strategies proposed in \Cref{sec:sampling}. For each of these cases, we compute the gradient using four different schemes: (i) vanilla BBVI gradient (BBVI: \Cref{eq:bbvi_gradient_mc}), (ii) BBVI gradient with finite difference (FD) gradient correction (BBVI+FD: \Cref{eq:grad_fd_bbvi_mean_mc}), (iii) BBVI gradient with control variate (CV) (BBVI+CV: \Cref{eq:grad_bbvi_cv_mc}), (iv) BBVI gradient with FD gradient and CV correction (BBVI+FD+CV: \Cref{eq:grad_bbvi_fd_cv_mean_mc}). We approximate the expectations in each of these gradients with the Monte Carlo sum, and the number of samples used to approximate this expectation (also called batch size) is treated as a hyper-parameter. We compare each of these four gradients with the true gradient (which can be derived analytically for this conjugate prior case), compute the relative error in percentage, and show how this error changes with batch size for different types of gradients in \Cref{fig:grad_error_cvg} for different dimensionalities and sampling strategies. Each row in the figure corresponds to a different sampling scheme, while each column represents a distinct problem dimension.  Different markers distinguish between different types of gradients used in our analysis.
We can make following observations from \Cref{fig:grad_error_cvg}:
\begin{itemize}
    \item Our proposed gradient (BBVI+FD+CV) method incurs up to four orders of magnitude less error compared to the vanilla BBVI method for all problem dimensions and sampling strategies.
    \item The error in vanilla BBVI gradient goes down with the batch size, but even with a very large batch size ($10^5$) the relative error with this method is quite high across all dimensionalities and sampling strategies. As compared to this with the proposed gradient method (BBVI+FD+CV) the relative error is less than $10^{-5}$ for all cases even with a minimal batch size of 10. This highlights the significant computational advantage of the proposed method over the traditional method.
    \item BBVI+FD and BBVI+CV seem to perform equally or better than the vanilla BBVI gradient in most of the cases. Further, in most cases, both seem to perform poorer than BBVI+FD+CV. The only exception is the Symmetric Normal sampling strategy, where BBVI+FD seems to perform equally well as BBVI+FD+CV.
    \item The proposed gradient has excellent scaling behavior as even with the dimension of 50, it incurs relative error of around $\mathcal{O}(10^{-5})$ for most cases even with the batch size of 10.
    \item Symmetric Normal appears to be the best sampling strategy, as with this strategy the BBVI+FD gradient follows the exact same trend as BBVI+FD+CV. This means we can use BBVI+FD gradient without requiring additional CV term computations. For this reason, symmetric normal is our sampling strategy of choice and is used in the rest of the numerical experiments.
\end{itemize}

\subsection{Physics-based inversion with synthetic data (initial condition inversion)}\label{sec:init_cond}
In our study, we direct our attention towards practical physics-based Bayesian inverse problems. Specifically, we tackle the challenging task of inferring the initial condition in the time-dependent heat conduction equation. This is analogous to an initial condition inversion for hydraulic head in a single-phase, confined aquifer groundwater flow problem. We set the source term to zero, and employ a constant conductivity field with a diffusivity of $\\alpha=0.064$ units. 
The corresponding forward problem is given by
\begin{align}\label{eq:transient_heat_cond}
    \nabla \cdot (\alpha \nabla u(\bm{s}, t)) &= \partial u(\bm{s}, t)/\partial t \qquad & \bm{s} \in \Omega, t \in (0, T] \\
    u(\bm{s}, 0) &= m(\bm{s}) \qquad & \bm{s} \in \Omega \\
    u(\bm{s}, t) &= g(\bm{s}, t) \qquad & \bm{s} \in \partial\Omega, t \in (0, T]
\end{align}
where $\Omega \subset \mathbb{R}^2$ is a square domain with length = $2\pi$ units. $u(\bm{s}, t)$ is temperature at location $\bm{s}$ at time t, and $m(\bm{s})$ is the initial condition for temperature. Here, the parameter to infer $\infv$ is the nodal values of initial condition $m(\bm{s})$ and the measurement $\bm{y}$ is the nodal values of final temperature $u(\bm{s}, T)$.

\begin{figure}[htbp]
\begin{center}
\subfigure[]{\includegraphics[width=0.5 \linewidth]{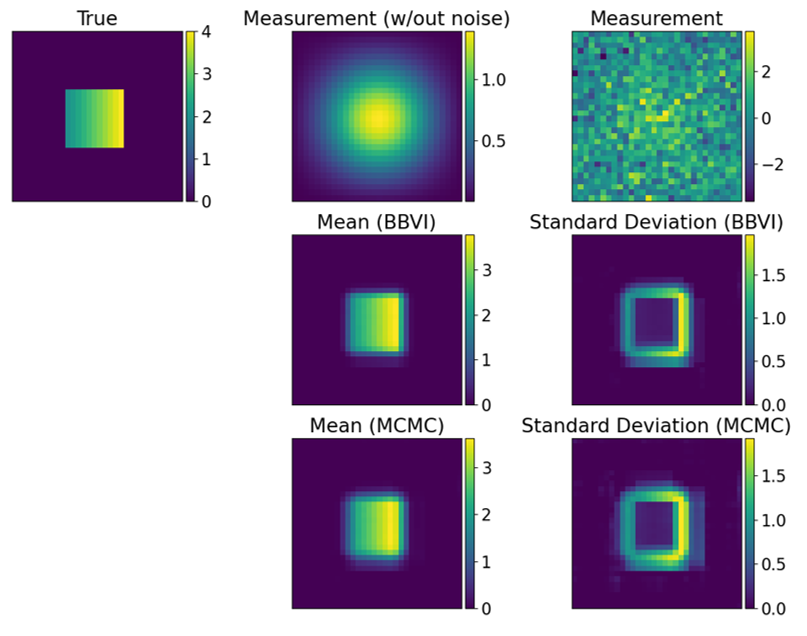}}
\hfill
\subfigure[]{\includegraphics[width=0.75\linewidth]{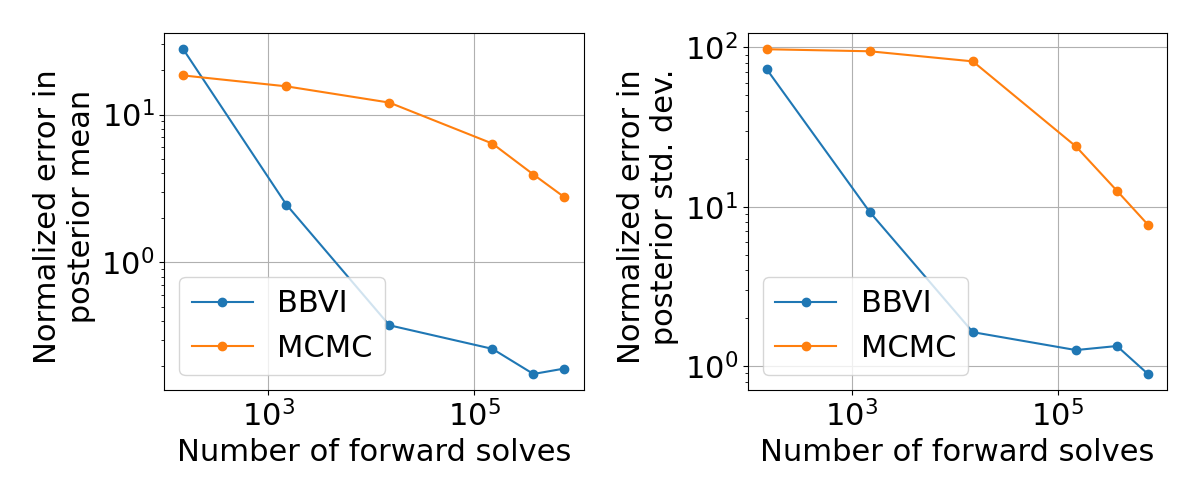}}
\end{center}
\caption{(a) Initial condition inversion. \textit{Top row}: true inferred field $\infv$, final temperature $\measv=\forward(\infv)$, measured temperature field $\nmeas=\measv+\noise$. \textit{Second and third row}: posterior mean and standard deviation obtained using BBVI and MCMC, respectively. (b) Normalized error in posterior statistics as a function of the number of forward solves for BBVI and MCMC.}
\label{fig:init_cond_inversion}
\end{figure}
Here, the initial condition is prescribed as zero everywhere inside the domain except in a rectangle region, where it varies linearly from left (with the value of 2 units) to right (with the value of 4 units), as can be seen from \Cref{fig:init_cond_inversion}(a). We choose the second-order finite difference scheme in the spatial domain and backward Euler scheme in the temporal domain to solve the forward problem in \eqref{eq:transient_heat_cond} numerically. This leads to the following discretized linear forward problem relating the inferred field (initial condition, $m(\bm{s})$) to the measured field (final temperature, $u(\bm{s}, T)$)
\begin{equation}\label{eq:forward_map}
    \bm{y} = \bm{F}\bm{x},
\end{equation}
where $\infv$ is a vector of nodal values of initial condition $m(\bm{s})$ and $\bm{y}$ is a vector of nodal values of final temperature field $u(\bm{s}, T)$. For our numerical experiment, we discretize the spatial domain in 32 nodal points in each direction and the temporal domain in 100 time steps. Given a noisy temperature field at $t=1$, characterized by a noise variance of 1, our goal is to recover the initial condition, i.e., the temperature field at t = 0. This problem presents a severe ill-posed nature due to information loss during the diffusion process and the presence of substantial measurement noise. (The measurement field was generated by adding additive Gaussian noise with noise variance of 1, i.e., $\nmeas = \measv + \bm{\eta}; \bm{\eta} \sim \mathcal{N}(0, \sigma^2\bm{I}), \sigma=1$). Our approach leverages a GAN-prior, trained on a parametric rectangular dataset utilized in prior studies \cite{patel2024multi}, within the 5-dimensional latent space of the GAN. The detailed architecture of the GAN is provided in \Cref{app:architecture}. For optimization, we employ the Adam optimizer \cite{kingma2014adam} in conjunction with the Normal Symmetric sampling scheme for BBVI. As a baseline, we compare our method against the random walk MCMC approach, often used with black-box simulators in physics-based inverse problems. We optimally tune the proposal variance for MCMC and set burn-in rate to 0.25.

Qualitative results, shown in \Cref{fig:init_cond_inversion}(a), indicate slightly superior reconstruction by BBVI. \Cref{fig:init_cond_inversion}(b) presents a quantitative analysis. We solve the inverse problem with a fixed number of forward solves for both methods and assess the error in posterior statistics. Notably, BBVI consistently demonstrates smaller errors and significantly faster convergence rates than MCMC, underscoring its superiority in addressing this challenging problem. Here, the number of forward solves for BBVI is equal to the batch size $\times$ number of iterations and for MCMC the number of forward solves is equal to the number of MCMC steps.

\subsection{Physics-based inversion with experimental data (hydraulic tomography)}\label{sec:tomo}
In this section, we demonstrate the efficacy of our proposed algorithm using a real-world experimental dataset. Our focus is on a laboratory-scale hydraulic tomography experiment where pressure/hydraulic head changes are recorded during a series of pumping tests to reconstruct the spatially distributed hydraulic conductivity field of a lab-scale sandbox. This is a critical yet challenging inverse problem in geophysics and petroleum engineering. The experiments were conducted at the University of Iowa under the supervision of Walter Illman and colleagues, and the dataset has been utilized in prior studies \cite{illman2007steady, Liu2011}. Detailed information regarding the sandbox flow-through tests can be found in \cite{illman2007steady}.
\begin{figure}[H]
    \centering
    \includegraphics[width=\textwidth]{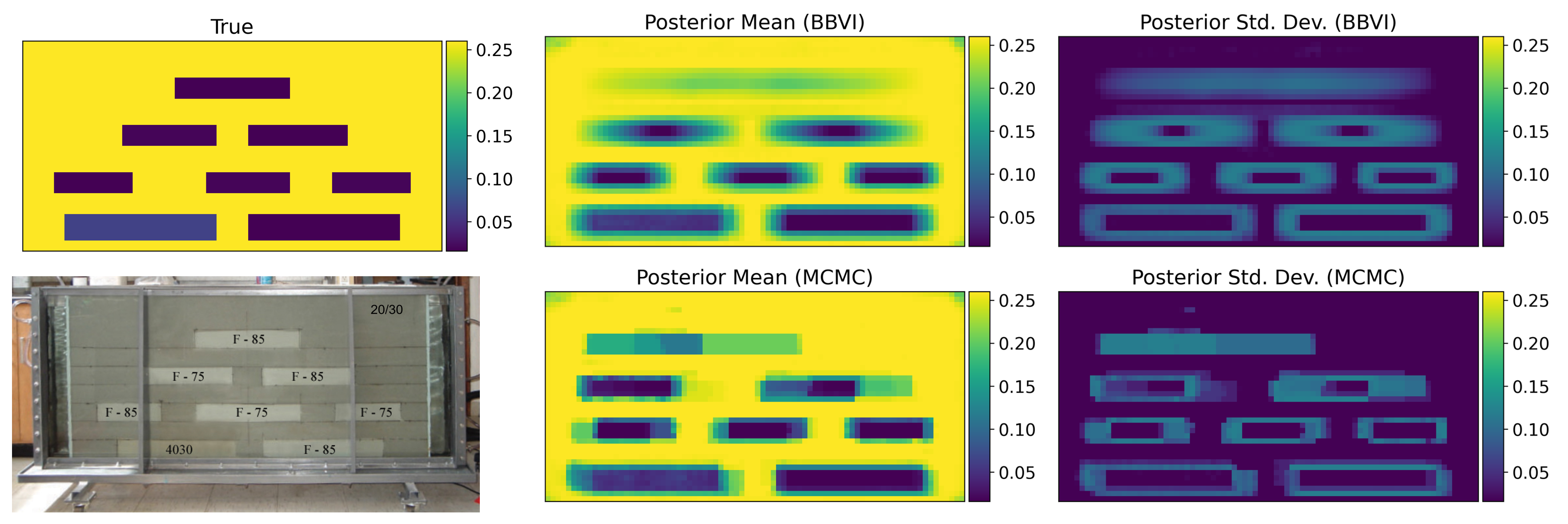}
    \caption{Hydraulic tomography using experimental data. \textit{First column}: (top) true permeability field, (bottom) photograph of the sandbox used during the experiment.  Figure reused from \cite{Liu2011}. The details of the sandbox flow-through tests can be found in \cite{illman2007steady}. \textit{Second column}: posterior mean obtained using BBVI and MCMC method. \textit{Third column}: posterior standard deviation obtained using BBVI and MCMC method.}
    \label{fig:tomo}
\end{figure}
The picture in the bottom left panel  of  \Cref{fig:tomo} illustrates the front view of the sandbox utilized in this experiment. Four distinct commercially available sands (labeled as F-85, F-75, 4030, and 20/30 in \Cref{fig:tomo} (left panel)) were employed in constructing the sandbox. The box comprises finer sand, with the background composed of coarser sand. Notably, eight rectangular slots (identified as F-85, F-75, 4030) were filled with low-permeability sand, while the background (20/30) was filled with higher-permeability sand. The true permeability values at various locations are depicted in \Cref{fig:tomo} (top left panel). On the rear side of the sandbox, 48 pressure sensors were installed to measure hydraulic head. Nine distinct pumping experiments at selected pressure sensor locations were conducted for hydraulic surveying, resulting in a total of 9 (pumping tests) $\times$ 47 (pressure readings at remaining sensor locations) = 423 measurements. Data from all nine experiments were utilized for inference purposes.

The governing equation for the forward model for this multi-well hydraulic survey is represented by:
\begin{equation}\label{eq:tomography}
\begin{aligned}
-\nabla \cdot (\kappa (\bm{s}) \nabla u (\bm{s})) &= f_i\delta(\bm{s}-\bm{a}), & \qquad & \bm{s} = (s_1, s_2) \in \Omega & \\
u (\bm{s}) &= g_i, & \qquad &\bm{s} = (s_1, s_2) \in \partial \Omega_g & \\
\kappa(\bm{s}) \nabla u (\bm{s}) &= h_i, & \qquad &\bm{s} = (s_1, s_2) \in \partial \Omega_h & \\
\end{aligned}
\end{equation}
Here, $\kappa$, $u$, and $\bm{a}$ represent hydraulic conductivity, hydraulic head, and the locations of circled ports, respectively. $f_i$, $g_i$, and $h_i$ denote the source, Dirichlet boundary condition, and flux boundary condition for the $i^{th}$ experiment ($i={1, 2, \dots, 9}$). The details of the forward model configuration can be found in \cite{Liu2011}.

For the inference process, we utilize GAN-based priors. The images for training the GAN was obtained by varying the horizontal and vertical locations of eight sand blocks as explained in detail in \cite{patel2024multi}. Detailed architectures for both the generator and disrcriminator models of GAN can be found in \Cref{app:architecture}. We use WGAN-GP loss function (\Cref{eq:wgan-gp}) for training due to its better stability property as explained in \Cref{sec:deep_generative_prior}. Again, we utilize MCMC as a baseline method for comparison. We conduct both MCMC and improved BBVI under two different scenarios: (i) fixed number of forward model evaluations and (ii) fixed CPU wall-clock time. Again, we use the MCMC method as a baseline.
\begin{table}[htbp]
\caption{Quantitative comparison of MCMC and BBVI}
\begin{minipage}{.5\linewidth}
\caption*{For a fixed number of forward solves}
\centering
\begin{tabular}{lcc}
\toprule
QoI & MCMC & \textbf{BBVI} \\
\midrule
Error $\downarrow$ & 31.58\% & \textbf{26.06\%} \\
Coverage (95\% CI) $\uparrow$ & 0.760 & \textbf{0.903} \\
Time (in seconds) $\downarrow$ & 108.25 & \textbf{11.07} \\
\bottomrule
\end{tabular}
\end{minipage}%
\begin{minipage}{.5\linewidth}
\caption*{For fixed CPU wall-clock time}
\centering
\begin{tabular}{lcc}
\toprule
QoI & MCMC & \textbf{BBVI} \\
\midrule
Error $\downarrow$ & 39.81\% & \textbf{26.09\%} \\
Coverage (95\% CI) $\uparrow$ & 0.274 & \textbf{0.900} \\
No. of forward solves $\uparrow$ & 3000 & \textbf{72000} \\
\bottomrule
\end{tabular}
\end{minipage}
\label{tab:tomo}
\end{table}
\Cref{tab:tomo} shows the quantitative results for both these cases. Further, the second and third columns of \Cref{fig:tomo} give the qualitative comparison of the posterior mean and standard deviation obtained using the proposed BBVI method and the baseline MCMC method for a fixed number (10,000) of forward model evaluation case. As can be seen from the figure, BBVI does a much better job of faithfully reconstructing the permeability field whereas MCMC has a hard time reconstructing some of the rectangular blocks. The same is reflected in \Cref{tab:tomo} (the fixed number of forward solves case), where BBVI consistently outperforms MCMC in relative error in posterior mean as well as coverage, while taking significantly less time due to the parallel processing of batch samples as opposed to the sequential nature of MCMC. (Note: Coverage  is defined as the ratio of the number of nodes (pixels) where the true value lies within the 95\% confidence interval (CI) determined by the posterior mean and standard deviation to the total number of nodes). \Cref{tab:tomo} also indicates that for the case where we compare BBVI and MCMC for the fixed CPU wall-clock time, BBVI still outperforms MCMC in all metrics. This is because, for a given time, BBVI can allow multiple forward evaluation due to its parallel (batch-wise) processing, whereas MCMC can accommodate very limited number of forward model evaluations resulting in poor overall performance.

\section{Conclusion}\label{sec:conclusion}
Our study presents a modular framework integrating black-box variational inference (BBVI) with deep generative priors to effectively address high-dimensional Bayesian inversion challenges in black-box forward model simulators. By introducing a novel gradient correction term and tailored (Symmetric Normal) sampling strategy for BBVI, we mitigate gradient errors across dimensions, ensuring scalability and efficiency even with limited batch sizes. Leveraging Generative Adversarial Network (GAN)-based priors enables the solution of complex high-dimensional inverse problems, surpassing traditional Markov Chain Monte Carlo (MCMC) methods in accuracy and convergence speed. Our validation on diverse datasets underscores the practical significance of our approach, offering a promising avenue for advancing Bayesian inference capabilities across scientific and engineering disciplines.  Additionally, we release our code and data used in this paper in a \href{https://github.com/dhruvpatel108/improved-bbvi.git}{GitHub repository}, making it easier for others to adapt our code for their own use cases with black-box solvers.

While our proposed method demonstrates significant advancements in high-dimensional Bayesian inversion, it is important to acknowledge certain limitations that pave the way for exciting future research directions. Firstly, our current approach relies on a multivariate Gaussian variational distribution, which may not be adequate for certain applications where the posterior distribution is complex and multi-modal. Future work will explore more expressive and complex variational distributions to address this challenge effectively. Additionally, extending our method to tackle more exotic inverse problems involving real-world data, such as those in geophysical or environmental sciences, presents an exciting avenue for further exploration and application of our framework. These efforts aim to enhance the versatility and applicability of our methodology across a wide range of scientific and engineering fields with the overarching goal of enabling the seamless integration of powerful black-box simulators for conducting efficient high-dimensional Bayesian inference.
\bibliographystyle{unsrt}  
\bibliography{references}

\section*{Appendix}
\appendix
\section{Derivation of \Cref{eq:bbvi_gradient}}\label{app:bbvi_gradient}
In this section, we provide the derivation of the BBVI gradient first proposed in \cite{ranganath2013black} for completeness.

We know that the ELBO for variational inference is given by (\Cref{eq:elbo})
\begin{equation}
    \mathcal{L}(\varparam) = \text{ELBO} = \ex{\infv \sim \qvar(\infv)}{\log p(\infv, \nmeas) - \log \qvar(\infv)}.
\end{equation}
In variational inference, we are interested in finding the optimal values of $\varparam^*$ such that it maximizes ELBO, i.e., $\varparam^* = \amax_{\varparam} \mathcal{L}(\varparam)$. In practice, we use gradient-based optimizers and maximize ELBO using gradient ascent. This requires computing $\nabla_{\varparam} \mathcal{L}$. This can be simplified as follows:
\begin{align}
    \gbbvi &= \nablavarparam \ex{\infv \sim \qvar(\infv)}{\log p(\infv, \nmeas) - \log \qvar(\infv)} \nonumber \\
    &= \nablavarparam \int_{\Omega_x} \{\log p(\infv, \nmeas) - \log \qvar(\infv)\} \qvar(\infv) \dinfv \nonumber \\
    &= \int_{\Omega_x} \nablavarparam [ \{ \log p(\infv, \nmeas) - \log \qvar(\infv)\} \qvar(\infv)] \dinfv \nonumber \\
    &= \underbrace{\int_{\Omega_x} \nablavarparam [\log p(\infv, \nmeas) - \log \qvar(\infv)] \qvar(\infv) \dinfv}_{A} + \underbrace{\int_{\Omega_x} \nablavarparam \qvar(\infv) [\log p(\infv, \nmeas) - \log \qvar(\infv)] \dinfv}_{B}. \label{eq:bbvi_a_b}
\end{align}
Next, let's look at each term separately.
\begin{align}
    A &= \int_{\Omega_x} \nablavarparam [\log p(\infv, \nmeas) - \log \qvar(\infv)] \qvar(\infv) \dinfv \nonumber\\
    &= - \int_{\Omega_x} \scoreinfv \qvar(\infv) \dinfv \nonumber\\
    &= - \int_{\Omega_x} \nablavarparam \qvar(\infv) \dinfv \nonumber\\
    &= -\nablavarparam \int_{\Omega_x} \qvar(\infv) \infv \nonumber\\
    &= -\nablavarparam 1 \nonumber\\
    &= 0. \label{eq:bbvi_a}
\end{align}
\begin{align}
    B &= \int_{\Omega_x} \nablavarparam \qvar(\infv) [\log p(\infv, \nmeas) - \log \qvar(\infv)] \dinfv \nonumber \\
    &= \int_{\Omega_x} \frac{\nablavarparam \qvar(\infv)}{\qvar(\infv)}\qvar(\infv)[\log p(\infv, \nmeas) - \log \qvar(\infv)] \dinfv \nonumber \\
    &= \int_{\Omega_x} \scoreinfv\qvar(\infv)\log p(\infv, \nmeas) \dinfv - \int_{\Omega_x} \scoreinfv\qvar(\infv)\log \qvar(\infv) \dinfv \nonumber \\
    &= \int_{\Omega_x} \scoreinfv\qvar(\infv)[\log \pn(\nmeas|\infv) + \log p(\infv)] \dinfv - \int_{\Omega_x} \scoreinfv\qvar(\infv)\log \qvar(\infv) \dinfv \nonumber \\
    &= \int_{\Omega_x} \scoreinfv\qvar(\infv)[\log \pn(\nmeas|\infv) + \log p(\infv) - \log \qvar(\infv)] \dinfv \label{eq:bbvi_b} 
\end{align}
By substituting \Cref{eq:bbvi_a,eq:bbvi_b} in \Cref{eq:bbvi_a_b}
\begin{align}
    \gbbvi &= \int_{\Omega_x} \scoreinfv\qvar(\infv)[\log \pn(\nmeas|\infv) + \log p(\infv) - \log \qvar(\infv)] \dinfv \nonumber \\
    &= \ex{\qvar(\infv)}{\scoreinfv [\log \plike(\nmeas - \forward(\infv)) + \log \priorinfv(\infv) - \log \qvar(\infv)]} \label{eq:bbvi_derivation}
\end{align}
which is the same equation as \Cref{eq:bbvi_gradient}

\section{Derivation of \Cref{eq:grad_fd_bbvi_mean}}\label{app:grad_fd_bbvi_mean}
We have $\qvar(\infv) = \mathcal{N}(\infv; \varmean, \bm{\Sigma})$ with $\bm{\Sigma}$ being a diagonal covariance matrix with the diagonal vector being $\varvar = [\sigma_i^2]_{i=1}^\Ninfv$ and $\vargamma = [\gamma_i=\log(\sigma_i)]_{i=1}^\Ninfv$. Now,
\begin{align}
\log \qvar(\infv) &= -\frac{\Ninfv}{2}\log(2\pi) - \sum_{i=1}^\Ninfv \log \sigma_i -\frac{1}{2}\sum_{i=1}^\Ninfv\left(\frac{x_i - \mu_i}{\sigma_i}\right)^2 \nonumber \\
&= -\frac{\Ninfv}{2}\log(2\pi) - \sum_{i=1}^\Ninfv \gamma_i -\frac{1}{2}\sum_{i=1}^\Ninfv\left(\frac{x_i - \mu_i}{e^{\gamma_i}}\right)^2 \label{eq:logq} \\
\implies \nabla_{\mu_k}\log \qvar(\infv)&= \frac{x_k - \mu_k}{\sigma_k^2} \label{eq:grad_logq_meank}
\end{align}

In order to derive \Cref{eq:grad_fd_bbvi_mean} from \Cref{eq:grad_fd_bbvi}, we need to show that the second term of \Cref{eq:grad_fd_bbvi} goes to $\bm{l'_{FD}}(\varmean)$. i.e., we need to show that $\bm{g} := \underset{q_{\varparam}(\infv)}{\mathbb{E}}\big[\nabla_{\varmean}\log q_{\varparam}(\infv) {\bm{l'_{FD}}(\varmean)^T(\infv - \varmean)}\big] = \bm{l'_{FD}}(\varmean)$ with
\begin{align}\label{eq:gk_expec}
    g_k &:=  \underset{q_{\varmean}(\infv)}{\mathbb{E}}\big[\nabla_{\varmean}\log q_{\varmean}(\infv) {\bm{l'_{FD}}(\varmean)^T(x_k - \mu_k)}\big]. 
\end{align}
Let $r = \{1, 2, \ldots, \Ninfv\} \setminus \{k\}$ and let $l'_k(\varmean)$ denote the $k^{th}$ element of the vector $\lfd(\varmean)$. By substituting \Cref{eq:grad_logq_meank} in \Cref{eq:gk_expec} and using the definition of $\qvar(\infv)$ we get,
\begin{align}
    g_k &= \frac{1}{(2\pi)^{\Ninfv/2}}\int_{\Omega_{\infvRV_r}} \left( \int_{\infvRV_k} l'_k(\varmean)(x_k-\mu_k)\left(\frac{x_k-\mu_k}{\sigma_k^2}\right)\frac{1}{\sigma_k} \text{exp}\left(-\frac{1}{2}\left(\frac{x_k-\mu_k}{\sigma_k}\right)^2\right) dx_k \right)\nonumber \\
     &\qquad\qquad\qquad\qquad\qquad \frac{1}{\prod_r \sigma_r}\text{exp}\left(-\frac{1}{2}\sum_r\left(\frac{x_r-\mu_r}{\sigma_r}\right)^2\right)\bm{dx_r} \nonumber \\
    &+ \frac{1}{(2\pi)^{\Ninfv/2}}\int_{\Omega_{\infvRV_r}}l'_r(\varmean)(x_r-\mu_r) \left(\int_{\Omega_{\infvRV_k}}\left(\frac{x_k-\mu_k}{\sigma_k^2}\right)\frac{1}{\sigma_k}\text{exp}\left(-\frac{1}{2} \left( \frac{x_k-\mu_k}{\sigma_k}\right)^2\right) dx_k \right) \nonumber \\
    &\qquad\qquad\qquad\qquad\qquad \frac{1}{\prod_r \sigma_r}\text{exp}\left(-\frac{1}{2}\sum_r\left(\frac{x_r-\mu_r}{\sigma_r}\right)^2\right)\bm{dx_r}. \label{eq:gk}
\end{align}
Here, $g_k = \textcolor{black}{g_{k_1}}+\textcolor{black}{g_{k_2}}$, where $g_{k_1}$ and $g_{k_2}$ refers to the first and the second term in \Cref{eq:gk}.

Now, let us simplify $g_{k_1}$ by setting $\frac{x-\mu}{\sigma} = t$
\begin{align}
    g_{k_1} &= \frac{1}{(2\pi)^{\Ninfv/2}}\int_{\Omega_{\infvRV_r}}\left(\int_{-\infty}^{\infty}l'_k(\varmean)\sigma_kt_k\frac{t_k}{\sigma_k}\frac{1}{\sigma_k}\text{exp}\left(-\frac{t_k^2}{2}\right)\sigma_k dt_k \right) \frac{1}{\prod_r \sigma_r}\text{exp}\left(-\frac{1}{2}\sum_rt_r^2\right)\prod_r \sigma_r \bm{dt_r} \nonumber \\
    &= l'_k(\varmean)\underbrace{\int_{-\infty}^{\infty} \cdots \int_{-\infty}^{\infty}}_{\text{r times}} \frac{1}{(2\pi)^\frac{\Ninfv-1}{2}}\text{exp}\left(-\frac{1}{2}\sum_rt_r^2 \right) \bm{dt_r}  \nonumber \\
    &= l'_k(\varmean) \label{eq:gk1}
\end{align}
Similarly, let us simplify $g_{k_2}$ next by setting $\frac{x-\mu}{\sigma} = t$
\begin{align}
    g_{k_2} &= \frac{1}{(2\pi)^{\Ninfv/2}}\int_{\Omega_{\infvRV_r}}l'_r(\varmean)\prod_{r} \left(\sigma_r t_r\right)\left(\int_{-\infty}^{\infty}\frac{t_k}{\sigma_k}\frac{1}{\sigma_k}\text{exp}\left(-\frac{t_k^2}{2}\right)\sigma_kdt_k\right)\frac{1}{\prod_r\sigma_r}\text{exp}\left(-\frac{1}{2}\sum_rt_r^2\right)\prod_r\sigma_r \bm{dt_r} \nonumber \\
    &= \frac{l'_r(\varmean)\prod_r\sigma_r}{(2\pi)^\frac{\Ninfv-1}{2}\sigma_k}\int_{\Omega_{\infvRV}}\cancelto{0}{\left(\int_{-\infty}^{\infty}t_k \frac{1}{\sqrt{2\pi}}\text{exp}\left(-\frac{t_k^2}{2}\right)dt_k\right)}\prod_rt_r\text{exp}\left(-\frac{1}{2}\sum_rt_r^2\right)\bm{dt_r} \nonumber \\
    &= 0 \label{eq:gk2}
\end{align}
So, from \Cref{eq:gk}, \Cref{eq:gk1}, and \Cref{eq:gk2}, we get $g_k = l'_k(\varmean)$, i.e., $\bm{g} = \bm{l'_{FD}}(\varmean)$.

\section{Derivation of \Cref{eq:grad_fd_bbvi_gamma}}\label{app:grad_fd_bbvi_gamma}
From \Cref{eq:logq},
\begin{align}\label{eq:grad_logq_gammak}
    \nabla_{\gamma_k}\log \qvar(\infv) &= -1+\left(\frac{x_k-\mu_k}{e^{\gamma_k}}\right)^2
\end{align}
Now again, in order to derive \Cref{eq:grad_fd_bbvi_gamma} from \Cref{eq:grad_fd_bbvi}, we need to show that the second term of \Cref{eq:grad_fd_bbvi} goes to $\bm{0}$. i.e., we need to show that $\bm{h} := \underset{q_{\varparam}(\infv)}{\mathbb{E}}\big[\nabla_{\vargamma}\log q_{\varparam}(\infv) {\bm{l'_{FD}}(\vargamma)^T(\infv - \vargamma)}\big] = \bm{0}$ with
\begin{align}\label{eq:hk_expec}
    h_k &:=  \underset{q_{\varparam}(\infv)}{\mathbb{E}}\big[\nabla_{\gamma_k}\log q_{\varparam}(\infv) {\bm{l'_{FD}}(\vargamma)^T(\infv - \vargamma)}\big]. 
\end{align}
Substituting \Cref{eq:grad_logq_gammak} in \Cref{eq:hk_expec} yields,
\begin{align}
    h_k &= \underset{q_{\varparam}(\infv)}{\mathbb{E}}\left[\left(-1 + \left(\frac{x_k - \mu_k}{e^{\gamma_k}}\right)^2\right){\bm{l'_{FD}}(\vargamma)^T(\infv - \vargamma)}\right] \nonumber \\
    &= \underbrace{\int_{\Omega_{\infvRV}}-\bm{l'_{FD}}(\vargamma)^T(\infv - \vargamma) \qvar(\infv) \bm{dx}}_{I} + \underbrace{\int_{\Omega_{\infvRV}}\bm{l'_{FD}}(\vargamma)^T(\infv - \vargamma)\left(\frac{x_k - \mu_k}{e^{\gamma_k}}\right)^2\qvar(\infv) \bm{dx}}_{II} \label{eq:hk_expanded}
\end{align}
Now, let us analyze each term I and II separately. Remember that $\qvar(\infv) = \mathcal{N}(\infv; \varmean, \bm{\Sigma})$ with $\bm{\Sigma}$ being a diagonal covariance matrix with the diagonal vector being $\varvar = [\sigma_i^2]_{i=1}^\Ninfv$ and $\vargamma = [\gamma_i=\log(\sigma_i)]_{i=1}^\Ninfv$.
\begin{align}
    I &= \int_{\Omega_{\infvRV}}-\bm{l'_{FD}}(\vargamma)^T(\infv - \vargamma) \cdot\mathcal{N}(\infv; \varmean, \bm{\Sigma}) \bm{dx} \nonumber\\
    &= -\bm{l'_{FD}}(\vargamma)^T \left(\int_{\Omega_{\infvRV}} \infv  \mathcal{N}(\infv; \varmean, \bm{\Sigma}) \bm{dx} - \vargamma \cancelto{1}{\int_{\Omega_\infvRV}  \mathcal{N}(\infv; \varmean, \bm{\Sigma}) \bm{dx}}\right) \nonumber \\
    &= -\bm{l'_{FD}}(\vargamma)^T(\varmean - \vargamma). \label{eq:hkI_solution}
\end{align}
Similarly
\begin{align*}
    II &= \int_{\Omega_{\infvRV}} \bm{l'_{FD}}(\vargamma)^T(\infv - \vargamma) \left(\frac{x_k - \mu_k}{e^{\gamma_k}}\right)^2 \cdot\mathcal{N}(\infv; \varmean, \bm{\Sigma}) \bm{dx}
\end{align*}
Let $r = \{1, 2, \ldots, \Ninfv\} \setminus \{k\}$ and let $l'_k(\vargamma)$ denote the $k^{th}$ element of the vector $\lfd(\vargamma)$. This yields
\begin{align}
    II &= \underbrace{\int_{\Omega_{\infvRV_r}}\int_{\Omega_{\infvRV_k}} l'_k(\vargamma)(x_k-\gamma_k)\left(\frac{x_k - \mu_k}{e^{\gamma_k}}\right)^2\qvar(\infv)dx_k\bm{dx_r}}_{IIa} \nonumber \\
    &\qquad\qquad +  \underbrace{\int_{\Omega_{\infvRV_r}}\int_{\Omega_{\infvRV_k}} \bm{l'_{r}}(\vargamma)(\infv_r - \vargamma_r) \left(\frac{x_k - \mu_k}{e^{\gamma_k}}\right)^2 \qvar(\infv) dx_k \bm{dx_r}}_{IIb} \label{eq:IIa_plus_IIb}
\end{align}
Next, let
\begin{align}
    \frac{x_i - \mu_i}{\sigma_i} = t_i &\Rightarrow x_i = \sigma_i t_i + \mu_i  \label{eq:tk_dist}\\
    & \Rightarrow x_i = e^{\gamma_i}t_i + \mu_i \nonumber\\
    & \Rightarrow dx_i = e^{\gamma_i}dt_i \qquad\text{and}\qquad x_i - \gamma_i = e^{\gamma_i}t_i + \mu_i - \gamma_i \label{eq:xi_minus_gammai}
\end{align}
and simplify IIa and IIb separately.
\begin{align}
    IIa &= \int_{\Omega_{\infvRV_r}} \left\{ \int_{\Omega_{\infvRV_k}} \frac{l'_k(\vargamma)(e^{\gamma_k}t_k + \mu_k - \gamma_k) t_k^2}{(2\pi)^{\Ninfv/2}\cancel{e^{\gamma_k}} \xcancel{\prod_{r}e^{\gamma_r}}} \text{exp}\left(-\frac{1}{2}t_k^2\right)\cancel{e^{\gamma_k}} dt_k\right\} \text{exp}\left(-\frac{1}{2}\sum_{r}t_r^2\right)\xcancel{\prod_{r}e^{\gamma_r}} \bm{dt_r} \nonumber \\
    &= \frac{l'_k(\vargamma)}{(2\pi)^{(\Ninfv-1)/2}}\int_{\Omega_{\infvRV_r}}\left\{\frac{e^{\gamma_k}}{\sqrt{2\pi}}\int_{\Omega_{\infvRV_k}} t_k^3 \text{exp}\left(-\frac{t_k^2}{2}\right)dt_k + \frac{(\mu_k - \gamma_k)}{\sqrt{2\pi}} \int_{\Omega_{\infvRV_k}} t_k^2 \text{exp}\left(-\frac{t_k^2}{2}dt_k\right) dt_k \right\} \text{exp}\left(-\frac{1}{2}\sum_{r} t_r^2\right) \bm{dt_r} \label{eq:IIa_expanded}
\end{align}
Now, $\frac{1}{\sqrt{2\pi}}\int_{\Omega_{\infvRV_k}} t_k^3 \text{exp}\left(-\frac{t_k^2}{2}\right)dt_k = 0$ and $\frac{1}{\sqrt{2\pi}}\int_{\Omega_{\infvRV_k}} t_k^2 \text{exp}\left(-\frac{t_k^2}{2}\right)dt_k = 1$ because as can be observed from \Cref{eq:tk_dist} $t_k\sim\mathcal{N}(t_k; 0, 1)$ and the second and third moment of standard normal distribution is one and zero respectively. Substituting this result in \Cref{eq:IIa_expanded} yields
\begin{align}
    IIa &= l'_k(\vargamma)(\mu_k - \gamma_k) \cancelto{1}{\int_{\Omega_{\infvRV_r}}\frac{1}{(2\pi)^{(\Ninfv-1)/2}}\text{exp}\left(-\frac{1}{2}\sum_r t_r^2 \right) \bm{dt_r}} \nonumber \\
    &= l'_k(\vargamma)(\mu_k - \gamma_k) \label{eq:IIa_final}
\end{align}
    
Next let us look at IIb
\begin{align}
    IIb &= \frac{\bm{l'_r}(\vargamma)}{(2\pi)^{\Ninfv/2}} \int_{\Omega_{\infvRV_r}} \left\{ \int_{\Omega_{\infvRV_k}}\frac{t_k^2}{\cancel{e^{\gamma_k}}}\text{exp}\left(-\frac{t_k^2}{2}\right) \cancel{e^{\gamma_k}} dt_k \right\} \frac{(\infv_r - \vargamma_r)}{\xcancel{\prod_{r}e^{\gamma_r}}}\text{exp}\left(-\frac{1}{2}\sum_{r}t_r^2\right)\xcancel{\prod_{r}e^{\gamma_r}}\bm{dt_r} \nonumber \\
    &=\frac{\bm{l'_r(\vargamma)}}{(2\pi)^{(\Ninfv-1)/2}}\int_{\Omega_{\infvRV_r}} \left\{ \cancelto{1}{\int_{\Omega_{\infvRV_k}} \frac{1}{\sqrt{2\pi}} t_k^2 \text{exp}\left(-\frac{t_k^2}{2}\right) dt_k} \right\} (\infv_r - \vargamma_r) \text{exp}\left(-\frac{1}{2}\sum_{r}t_r^2\right) \bm{dt_r} \nonumber \\
    &= \frac{\bm{l'_r(\vargamma)}}{(2\pi)^{(\Ninfv-1)/2}} \int_{\Omega_{\infvRV_r}} \left( e^{\vargamma_r}\bm{t_r} + \varmean_r - \vargamma_r  \right) \text{exp}\left(-\frac{1}{2}\sum_{r}t_r^2\right) \bm{dt_r} \qquad (\because \Cref{eq:xi_minus_gammai}) \nonumber \\
    &= \bm{l'_r}(\vargamma) \left[ e^{\vargamma_r} \cancelto{0}{\int_{\Omega_{\infvRV_r}} \frac{\bm{t_r}}{(2\pi)^{(\Ninfv-1)/2}} \text{exp}\left(-\frac{1}{2}\sum_r t_r^2 \right) \bm{dt_r}} + (\varmean_r - \vargamma_r)\cancelto{1}{ \int_{\Omega_{\infvRV_r}} \frac{1}{(2\pi)^{(\Ninfv-1)/2}}\text{exp}\left(-\frac{1}{2}\sum_r t_r^2\right) \bm{dt_r}} \right] \nonumber \\
    &= \bm{l'_r}(\vargamma)(\varmean_r - \vargamma_r) \label{eq:IIb_final}
\end{align}
So, from \Cref{eq:IIa_plus_IIb}, \Cref{eq:IIa_final}, and \Cref{eq:IIb_final}
\begin{align}
    II &= IIa + IIb \nonumber \\
    &= l'_k(\vargamma)(\mu_k - \gamma_k)  + \bm{l'_r}(\vargamma)(\varmean_r - \vargamma_r) \nonumber \\ 
    &= \lfd(\vargamma)^T(\varmean - \vargamma) \label{eq:hkII_solution}.
\end{align}
Now, from \Cref{eq:hk_expanded}, \Cref{eq:hkI_solution}, and \Cref{eq:hkII_solution}
\begin{align}
    h_k &= I + II \nonumber \\
    &= -\lfd(\vargamma)^T(\varmean - \vargamma) + \lfd(\vargamma)^T(\varmean - \vargamma) \nonumber \\
    &= 0.
\end{align}

\section{Details of the model architectures}\label{app:architecture}
In this section, we describe the architectures of different deep learning models (used as a prior or surrogate forward model) for various inverse problems. Some of the nomenclature we use are as follows:
\begin{enumerate}
		\item FC($n$) --- Fully connected layer of width $n$.
            
            \item LReLU($\alpha$), ReLU TanH --- Leaky rectified linear unit (with negative slope parameter $\alpha$), rectified linear unit, and hyperbolic tangent activation functions, respectively.
  		\item BN --- batch normalization.

            \item Conv2D ($c_{\mathrm{out}}$, $k$, $s$, $p$) --- 2D convolution layer $c_{\mathrm{out}}$ output channels, kernel size $(k,k)$, stride $s$ and padding $p$.

            \item Conv2D ($c_{\mathrm{out}}$, ($k_v$, $k_h$), $s$, $p$) --- 2D convolution layer $c_{\mathrm{out}}$ output channels, kernel size $(k_v, k_h)$, stride $s$ and padding $p$.
            
		\item Tr. Conv2D ($c_{\mathrm{out}}$, $k$, $s$, $p$) --- 2D transpose convolution layer with $c_{\mathrm{out}}$ output channels, kernel size $(k,k)$, stride $s$, padding $p$.

            \item Tr. Conv2D ($c_{\mathrm{out}}$, ($k_v, k_h$), $s$, $p$) --- 2D transpose convolution layer with $c_{\mathrm{out}}$ output channels, kernel size $(k_v, k_h)$, stride $s$, padding $p$.
\end{enumerate}

\begin{figure}
    \centering
    \includegraphics[width=0.55\linewidth]{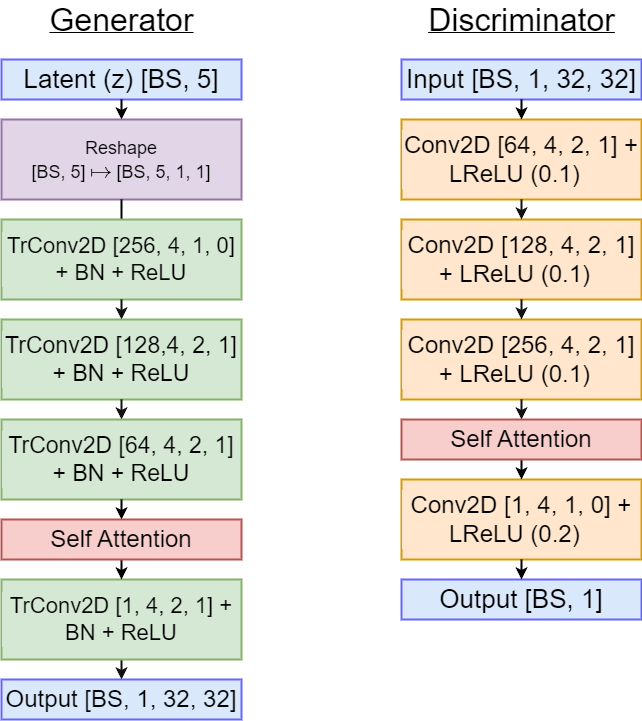}
    \caption{Architectures for the initial condition inversion problem (\Cref{sec:init_cond})}
    \label{fig:arch_init_cond}
\end{figure}
\begin{figure}
    \centering
    \includegraphics[width=0.55\linewidth]{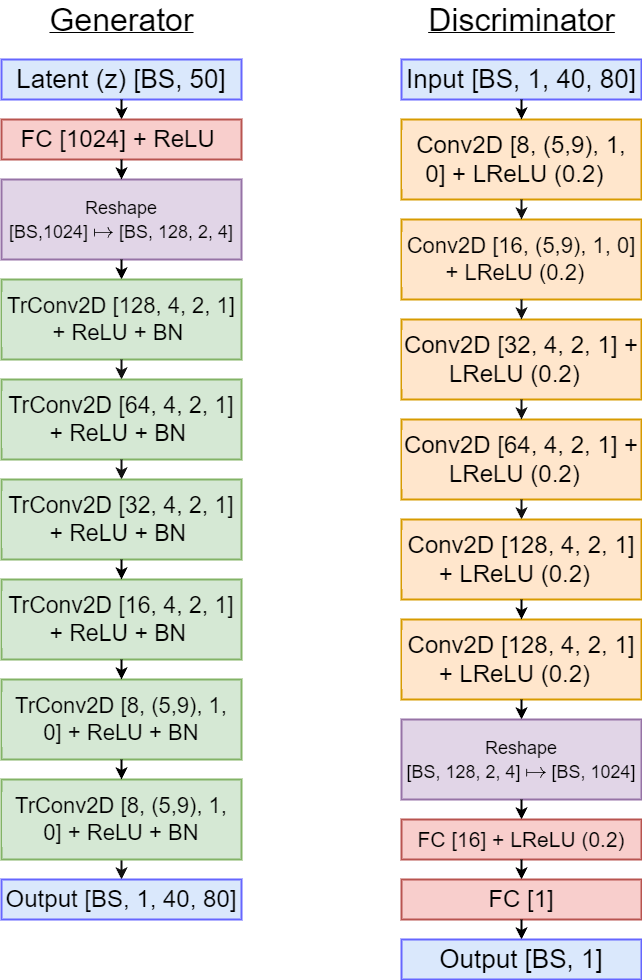}
    \caption{Architectures for the hydraulic tomography problem (\Cref{sec:tomo})}
    \label{fig:arch_real_tomo}
\end{figure}

\end{document}